\documentclass{xiaomiev}
\usepackage{lmodern}

\usepackage{amsmath,amssymb}
\usepackage{array,tabularx,longtable,enumitem,xspace}
\usepackage{multicol}
\DeclareFontShape{T1}{xiaomiev}{m}{n}{<-> s * [1] xiaomiev/xiaomiev}{}
\DeclareFontShape{T1}{xiaomiev}{b}{n}{<-> s * [1] xiaomiev/xiaomiev}{}
\DeclareFontShape{T1}{xiaomiev}{bx}{n}{<-> s * [1] xiaomiev/xiaomiev}{}
\makeatletter
\providecommand{\@bottomtitlebar}{}
\makeatother
\newcommand{\Ours}{\texttt{Xiaomi-Robotics-U1}\xspace}
\newcommand{\ShortOurs}{\texttt{U1}\xspace}
\newcommand{\ScanAR}{\textsc{scanAR}\xspace}

\newif\ifdraftnotes
\draftnotestrue

\newcolumntype{Y}{>{\raggedright\arraybackslash}X}
\newcolumntype{C}{>{\centering\arraybackslash}X}
\newcommand{\up}{\ensuremath{\uparrow}}
\newcommand{\down}{\ensuremath{\downarrow}}
\setlist[itemize]{leftmargin=1.4em,itemsep=2pt,topsep=3pt}
\setlist[enumerate]{leftmargin=1.7em,itemsep=2pt,topsep=3pt}
\hypersetup{pdftitle={Xiaomi-Robotics-U1: Controllable Multi-View Generation and Editing for Embodied Intelligence},pdfauthor={Xiaomi Robotics}}

\title{Xiaomi-Robotics-U1:\\Controllable Multi-View Generation and Editing\\for Embodied Intelligence}
\author{Xiaomi Robotics}
\abstract{Visual diversity is essential for learning robot policies from limited demonstrations, yet language-controlled editing must preserve fine details and consistency across robot cameras. We present \Ours, a 34B-parameter autoregressive model for embodied multi-view editing. To our knowledge, U1 is the first general embodied editor to jointly support shape-preserving transfer, replacement, addition, removal, and spatial movement through a direct \emph{multi-view Image + instruction $\rightarrow$ multi-view Image} interface, moving beyond intermediate-representation-conditioned style transfer to general scene interventions. We co-train U1 with state-conditioned multi-view scene generation from robot proprioception and scene descriptions alongside general image synthesis so the model learns robot arm configurations and cross-camera geometry, then refine editing control with VLM-rewarded GRPO and self-distillation. On a 336-case benchmark scored by Gemini~4 Argon, U1 achieves the highest measured instruction-following at 6.75/10 and multi-view consistency at 6.54/10 among nine evaluated general editors, including Nano Banana 2.1 and GPT-Image-2.5-Sunburst. Co-training \texttt{XR-1} policies with edited observations without downstream filtering raises OOD success from $4.4\%$ to $16.3\%$ across 12 simulated generalization tasks in RoboDojo and from $11.1\%$ to $82.2\%$ across five real-robot tasks using 1--8 hours of demonstrations each. The augmented policies also follow task instructions more reliably under visual shifts, selecting target objects while ignoring distractors. Code and checkpoints are available at
\url{https://robotics.xiaomi.com/xiaomi-robotics-u1.html}.
}
\begin{document}
\maketitle

\section{Introduction}
\label{sec:introduction}

Visuomotor policies trained from a few hours of demonstrations remain brittle under changes in illumination, workspace surfaces, backgrounds, and surrounding clutter. A vision-language-action policy must still locate target objects, ignore distractors, and resolve contact-critical geometry across all onboard cameras. Generative data augmentation can broaden visual coverage without collecting new trajectories, provided that edits across head and wrist views depict one coherent 3D scene despite wide viewpoint differences and partial occlusions.

\begin{figure}[t]
\centering
\includegraphics[width=\linewidth]{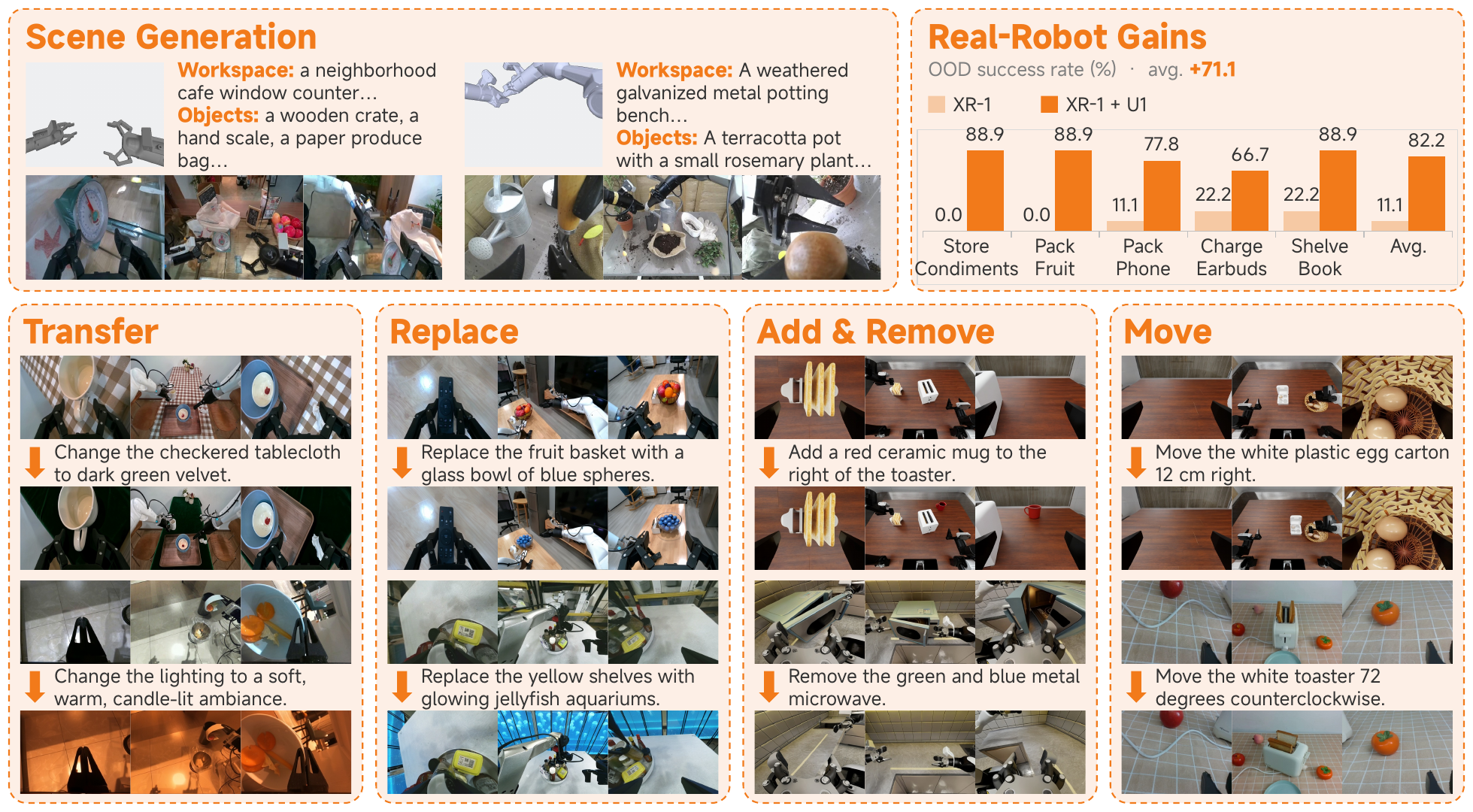}
\caption{Overview of \Ours{}, a unified autoregressive framework for embodied multi-view editing co-trained with state-conditioned scene generation. \textbf{Scene Generation:} conditioned on text-serialized robot proprioception and a structured scene description, \ShortOurs{} synthesizes synchronized left-wrist, head, and right-wrist views. \textbf{Multi-View Editing:} source triplets and edited outputs across transfer, replacement, addition, removal, and spatial movement. \textbf{Real-Robot Gains:} out-of-distribution success rates of \texttt{XR-1} trained without and with \ShortOurs-edited demonstrations across five bimanual manipulation tasks.}
\label{fig:overview}
\end{figure}

Existing embodied transfer pipelines rely on structural intermediates to preserve scene geometry: Cosmos-Transfer1~\cite{nvidia2025cosmostransfer} conditions on multimodal spatial maps, GigaWorld-0~\cite{gigaworld2025} uses depth and surface normals, and Xiaomi-Robotics-U0~\cite{xiaomi_u0_source} performs multi-view depth-guided transfer. Because estimated depth and normal maps omit fine surface markings such as case seams and outlet slots, conditioning without source RGB can erase cues essential for contact-rich alignment. In our earlier U0 pipeline, training directly on raw transfers degraded fine manipulation until depth-agreement filtering discarded roughly $80\%$ of generated samples. Changing scene layout through object addition, removal, or replacement further requires modifying the intermediate geometric map itself before rendering.

We present \Ours{}, a 34B-parameter autoregressive model that maps synchronized multi-view RGB observations and a language instruction directly to edited multi-view RGB images. To our knowledge, \ShortOurs{} is the first embodied multi-view editor to unify shape-preserving \textbf{transfer}, \textbf{replace}, \textbf{add}, \textbf{remove}, and \textbf{move} within a single RGB-conditioned interface, covering single instructions, multi-instruction compositions, and open-vocabulary state changes. Coherent editing across wide-baseline head and wrist cameras requires modeling bimanual arm poses and camera frustum geometry. We therefore co-train \ShortOurs{} in the same token-prediction architecture on state- and description-conditioned multi-view scene generation alongside general text-to-image and any-to-image synthesis, which teaches embodiment-aware multi-view geometry and supports source-free observation synthesis, before refining the editor with VLM-rewarded GRPO and self-distillation.

In scene generation, \ShortOurs{} produces multi-view observations that match specified arm states and close-range wrist perspectives where general image generators lose cross-view coherence. On a 336-case embodied editing benchmark scored by Gemini~4 Argon, \ShortOurs{} attains the strongest instruction adherence and cross-view consistency among nine general image editors, surpassing closed-source systems including Nano Banana~2.1 and GPT-Image-2.5-Sunburst on both criteria. Using offline \ShortOurs{} edits in a $1{:}1$ mixture with recorded trajectories substantially improves out-of-distribution generalization of \texttt{Xiaomi-Robotics-1}~\cite{xiaomi2026robotics1} across both 12 simulated generalization tasks in RoboDojo~\cite{chen2026robodojo} and five bimanual real-robot tasks, raising real-robot out-of-distribution success from $11.1\%$ to $82.2\%$ without downstream sample filtering or action relabeling. Consistent multi-view clutter and appearance synthesis markedly reduces distractor grasps while preserving contact-level precision.

Our main contributions are:
\begin{itemize}
    \item A unified autoregressive framework for direct embodied multi-view RGB editing that co-trains with state-conditioned scene generation and iteratively improves editing through supervised post-training, VLM-rewarded GRPO, and self-distillation.
    \item A general language-controlled interface extending embodied transfer to consistent replacement, addition, removal, and spatial movement.
    \item Policy evaluations across 12 simulated RoboDojo generalization tasks and five few-shot real-robot tasks demonstrating stronger OOD generalization, improved use of fixed demonstrations, and reliable task-level instruction adherence.
\end{itemize}
We also propose \ScanAR{}, a parallel decoding method that achieves a $13.1\times$ speedup in autoregressive image generation with only a slight drop in editing quality.
\label{sec:intro-end}

\section{Method}
\label{sec:method}

\begin{figure}[t]
\centering
\includegraphics[width=\linewidth]{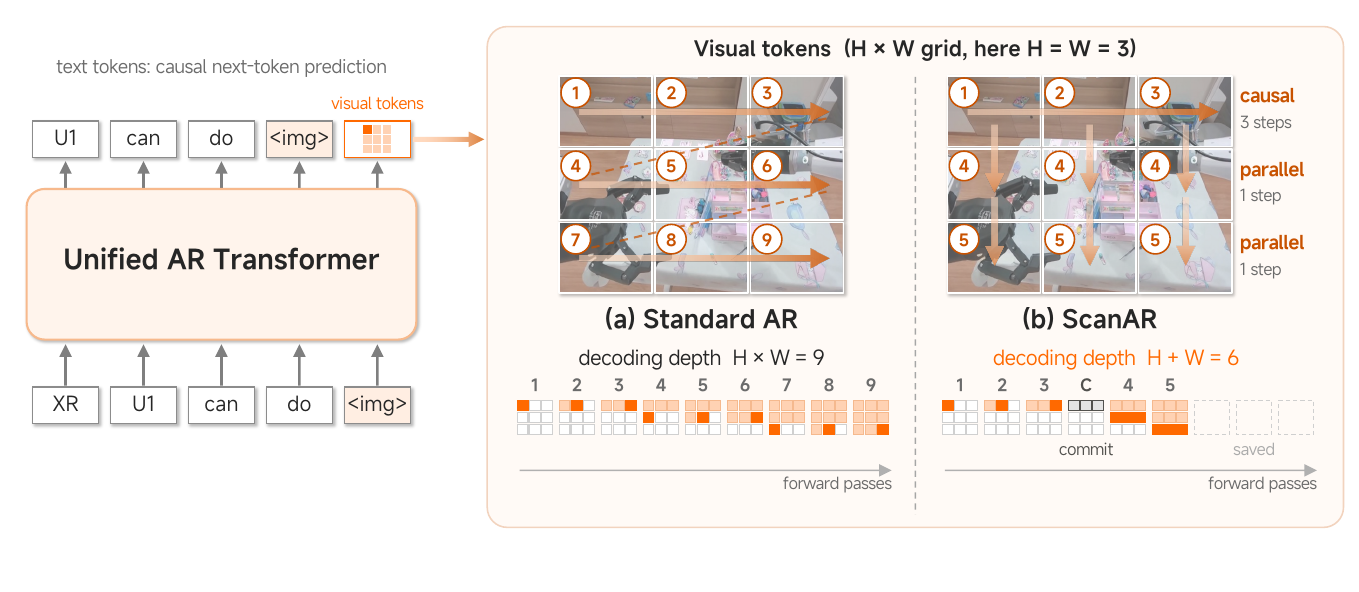}
\caption{%
Unified autoregressive architecture and decoding schemes of \Ours{}. Multimodal task inputs are serialized into a shared token sequence and trained with next-token cross-entropy. (a)~Standard AR predicts visual tokens sequentially in raster order. (b)~\ScanAR{} decodes the first row causally, runs one commit pass, and predicts each subsequent row in parallel, reducing visual decoding depth from $HW$ to $H+W$.
}
\label{fig:structure}
\end{figure}

\begin{figure}[tp]
\centering
\includegraphics[width=\linewidth]{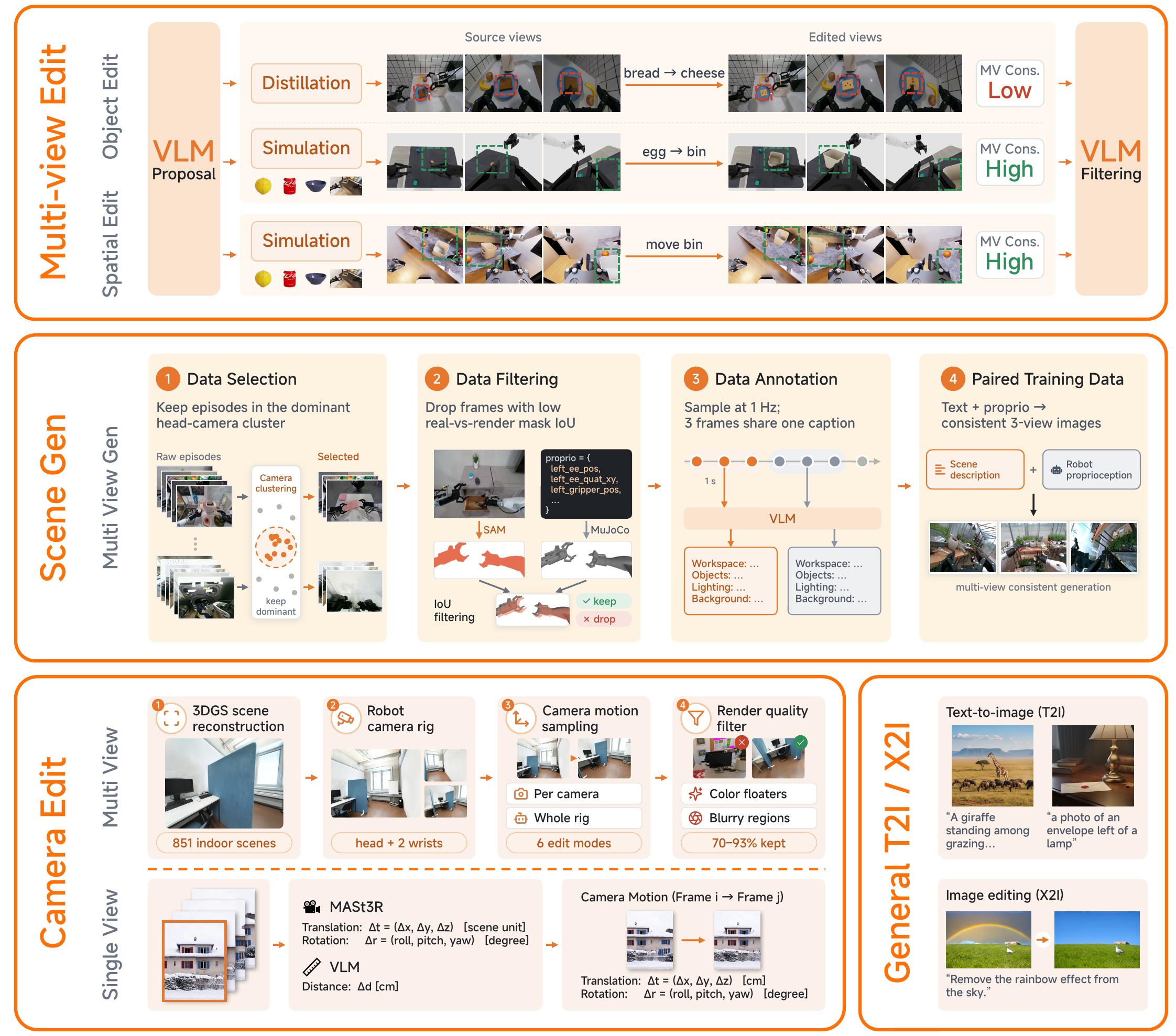}
\caption{%
Data construction for multi-view editing in Section~\ref{sec:mv-editing} at top, state-conditioned scene generation in Section~\ref{sec:state-generation} in the middle, and auxiliary camera-view editing with representative general T2I and X2I samples in Section~\ref{sec:cotrain} at bottom. Dashed boxes indicate edited regions colored by the prompt-level consistency tag \emph{MV Cons.}, which is set to Low for non-lighting Qwen-Image-2.1 distillations and High for simulated and self-distilled pairs; inference always conditions on High.
}
\label{fig:data_duration}
\end{figure}

\Ours{} focuses on embodied multi-view RGB editing and jointly models state-conditioned embodied scene generation, general text-to-image generation, and general any-to-image editing within one decoder-only autoregressive architecture. Figure~\ref{fig:structure} illustrates the unified sequence interface and decoding schemes, and Figure~\ref{fig:data_duration} summarizes how the training corpora are constructed. Section~\ref{sec:mv-editing} formulates instruction-guided multi-view editing and Section~\ref{sec:state-generation} presents co-trained state-conditioned scene generation, followed by unified supervised post-training, VLM-rewarded reinforcement learning, row-parallel decoding with \ScanAR{}, and offline policy augmentation.

\subsection{Instruction-Guided Editing of Embodied Multi-View Observations}
\label{sec:mv-editing}
Unlike depth-conditioned transfer in U0~\cite{xiaomi_u0_source}, \ShortOurs{} conditions directly on synchronized source RGB views $\mathcal I=(I^{(1)},\ldots,I^{(V)})$ and a natural-language edit instruction $e$ to predict edited views $\mathcal I'$, where embodied triplets use $V=3$ cameras ordered as $(I^{\mathrm{head}},I^{\mathrm{left}},I^{\mathrm{right}})$. Let $(E,D)$ denote the visual tokenizer encoder and decoder mapping each RGB view to and from an $H\times W$ grid of discrete visual tokens $Z^{(v)}=E(I^{(v)})$, and write $Z=(Z^{(1)},\ldots,Z^{(V)})$ for the multi-view token set. Given source tokens $Z_{\mathrm{src}}=E(\mathcal I)$, the autoregressive model with parameters $\theta$ forms a multimodal prefix and predicts edited target tokens $Z'$:
\begin{equation}
C_{\mathrm{edit}}=\operatorname{Serialize}(\mathrm{edit},\,e,\,Z_{\mathrm{src}}),\qquad
Z'\sim p_\theta(Z'\mid C_{\mathrm{edit}}),\qquad
\mathcal I'=D(Z'),
\label{eq:edit-interface}
\end{equation}
where $\operatorname{Serialize}$ concatenates control, text, and raster-flattened visual tokens with view delimiters into a single sequence. Decoding target views in the order head, left wrist, right wrist lets the global workspace layout in the head view condition the two close-range wrist views, while retaining $Z_{\mathrm{src}}$ in context gives the decoder direct access to fine surface geometry, textures, and lighting cues outside the edited region.

Table~\ref{tab:edit-taxonomy} summarizes the five supported operations: transfer, replace, add, remove, and move. Transfer alters color, material, or scene illumination while preserving object geometry and pose; replace substitutes a workspace surface, background, or foreground object with a new entity; and add, remove, and move insert, delete, or spatially transform individual objects through translation or in-place rotation.
\begin{table}[t]
\centering
\small
\caption{Taxonomy of the five multi-view editing operations supported by \ShortOurs{}.}
\label{tab:edit-taxonomy}
\begin{tabularx}{\linewidth}{@{}lYYY@{}}
\toprule
Edit type & Edited element & Intended modification & Typical preservation requirement \\
\midrule
Transfer & Workspace, background, foreground object, or lighting & Color or material only; for lighting, the illumination and associated shadows & Shape, size, and position of the element; for lighting, scene geometry and identity \\
Replace & Workspace, background, or foreground object & Substitute the element with a different one & Robot state and unrelated content \\
Add & Object & Place a new object at a specified location & Unrelated scene content \\
Remove & Object & Take a specified object out of the scene & Unrelated scene content \\
Move & Object & Translate a specified object by a given distance and direction, or rotate it by a given angle & Object identity and unrelated content \\
\bottomrule
\end{tabularx}
\end{table}

Because head and wrist cameras differ sharply in field of view and occlusion, multi-view consistency requires every output view to reflect the projection of one shared 3D intervention rather than identical image-space changes: an edited object may appear in one wrist view and remain outside the frustum of the other. All directional instructions such as left or forward are anchored to the egocentric frame of the head camera so that spatial references remain unambiguous across cameras.

\begin{figure*}[t]
  \centering
  \includegraphics[width=\textwidth]{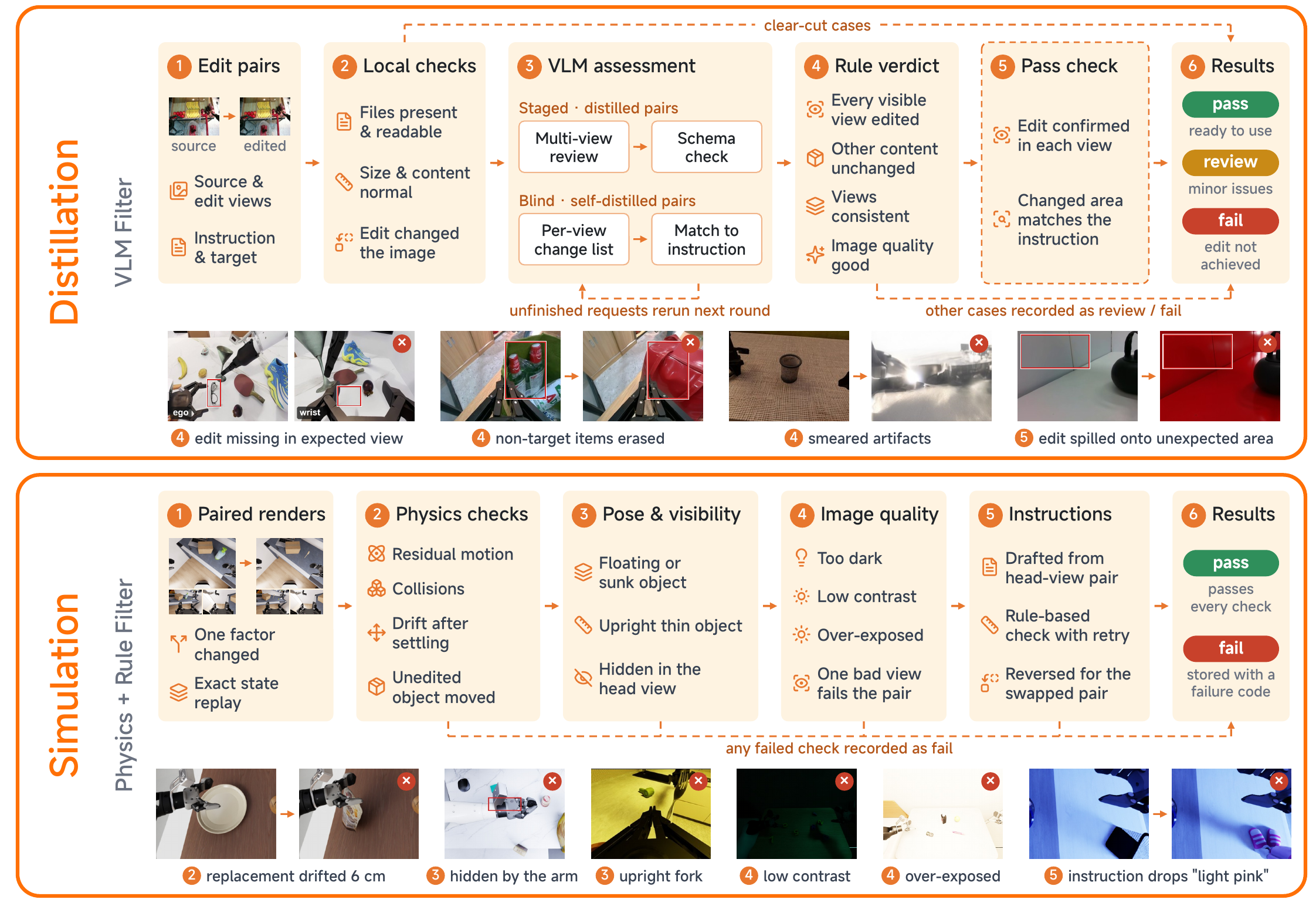}
\caption{Complementary filtering pipelines for multi-view editing supervision.
\textbf{Top:} Distilled and self-distilled pairs go through local checks, VLM assessment with staged review for distilled pairs and instruction-blind change listing for self-distilled pairs, rule-based verdicts, and pass verification, ending as pass, review, or fail.
\textbf{Bottom:} Simulated Genie Sim~3.0 pairs go through physics, pose and visibility, and image-quality checks, followed by forward and reverse instruction generation with rule-based validation.
The bottom row of each panel shows rejected examples numbered by the stage that rejects them.}
  \label{fig:filter}
\end{figure*}

\paragraph{Editing data.}
Supervised editing pairs $(\mathcal I,e,\mathcal I')$ draw from three complementary sources. For teacher distillation, synchronized triplets from AgiBotWorld-Beta~\cite{agibot2025colosseo}, Galaxea Open-World~\cite{jiang2025galaxea}, Genie Sim~3.0~\cite{yin2026geniesim30}, InternData-A1~\cite{tian2026interndata}, and RoboCOIN~\cite{wu2025robocoin} are captioned by a VLM, paired with category-balanced edit proposals, vertically stacked for joint editing by Qwen-Image-2.1~\cite{wu2025qwenimage}, and split back into per-camera views. For physics-grounded simulation in Genie Sim~3.0, randomized dual-arm poses, workspaces, lighting, and settled 3D assets form a source snapshot from which single-object additions, removals, replacements, and all spatial movements are re-settled under physics while keeping unedited bodies and cameras fixed. For self-distillation, an RL-tuned \ShortOurs{} checkpoint regenerates targets on the real-data proposals, replacing the initial Qwen-Image-2.1 multi-view distillations in final training. Each prompt carries a consistency tag set to Low for non-lighting teacher distillations and High for simulated and self-distilled pairs; inference always requests High.

\paragraph{Quality filtering.}
Distilled and simulated pairs are curated through the two pipelines in Figure~\ref{fig:filter}. On 2D distilled and self-distilled pairs, local checks first reject corrupted files, degenerate exposures, and no-op outputs; a VLM then evaluates view-wise edit execution and content preservation using staged review for teacher distillations and instruction-blind change listing for self-distillation; rule-based verdicts and a final check that each changed area matches the instruction retain only verified passes without off-target spillover. On 3D simulated pairs, rule-based audits reject residual motion, interpenetration, settling drift, floating, sunk, or upright thin objects, occluded or barely visible targets in the head view, imperceptible symmetric rotations, and poor exposure; a VLM then drafts forward and reverse instructions from the before/after head views, both of which must pass rule-based validation.

\subsection{State-Conditioned Multi-View Scene Generation}
\label{sec:state-generation}

\paragraph{Task definition.}
Consistent multi-view editing across wide-baseline cameras requires understanding how bimanual arm configurations and workspace layouts project into head and wrist views. We jointly model state-conditioned multi-view scene generation so that \ShortOurs{} learns this embodiment-and-camera geometry directly from robot recordings and can also synthesize observations without source images. Given a robot embodiment identifier $m$, a structured scene description $d$, and proprioceptive state $s$, the model forms prefix $C_{\mathrm{gen}}=\operatorname{Serialize}(\mathrm{gen},\,m,\,d,\,s)$, samples $V=3$ view token grids $Z\sim p_\theta(Z\mid C_{\mathrm{gen}})$ in the same head, left-wrist, right-wrist order as Section~\ref{sec:mv-editing}, and decodes synchronized observations $\mathcal I=D(Z)$ that match the semantics of $d$, place both arms at configuration $s$, and remain geometrically consistent across viewpoints.

\paragraph{Structured scene description.}
Each description $d$ is partitioned into four fields: Workspace specifies the surface material, color, texture, and geometry; Objects specifies non-robot items, their visual attributes, and coarse workspace placement; Lighting specifies illumination direction, color temperature, and cast shadows; and Background specifies the surrounding room or environment. Robot appearance and pose are excluded from $d$ because they are fully specified by $m$ and $s$, decoupling scene content from arm configuration.

\paragraph{Proprioceptive state.}
Proprioception is serialized as JSON text containing the end-effector pose and gripper opening of both arms in the robot base frame:
\begin{equation}
s=\bigl(\mathbf p_{\mathrm L},\mathbf q_{\mathrm L},g_{\mathrm L},\ \mathbf p_{\mathrm R},\mathbf q_{\mathrm R},g_{\mathrm R}\bigr),
\label{eq:scene-state}
\end{equation}
where subscripts $\mathrm L$ and $\mathrm R$ index the left and right arms, $\mathbf p_{\mathrm L},\mathbf p_{\mathrm R}\in\mathbb R^{3}$ denote 3D positions in meters, $\mathbf q_{\mathrm L},\mathbf q_{\mathrm R}\in\mathbb R^{4}$ denote orientations as unit quaternions, and $g_{\mathrm L},g_{\mathrm R}\in\mathbb R$ denote scalar gripper apertures in the native controller scale of embodiment $m$.

\paragraph{Embodiments.}
Training spans four bimanual platforms providing synchronized head and dual-wrist views under the state convention of Equation~\ref{eq:scene-state}: the ARX dual-arm robot, AgiBot G1, AgileX Aloha, and simulated AgiBot G2 in Genie Sim~\cite{yin2026geniesim30}.

\paragraph{Training data construction.}
As illustrated in the middle panel of Figure~\ref{fig:data_duration}, episodes of each embodiment are first clustered by calibrated head-camera parameters, retaining only the dominant cluster to reduce projection drift across recordings. Arm masks segmented by SAM in the recorded head view are compared against MuJoCo arm renders at state $s$, discarding frames with low mask intersection over union. Synchronized view triplets are sampled at 1~Hz and annotated by a vision-language model across the four description fields, with one description shared across every three consecutive sampled steps; each training sample pairs $m$, $d$, and $s$ at the sampled step with the synchronized head and dual-wrist RGB views.

\subsection{Unified Co-Training with General T2I and X2I}
\label{sec:cotrain}
Supervised post-training optimizes next-token cross-entropy jointly across embodied multi-view editing, state-conditioned scene generation, general T2I, and general X2I, pairing broad visual priors from general corpora with embodiment- and view-consistent supervision from robot data.

\paragraph{Supervised fine-tuning data.}
Alongside multi-view editing from Section~\ref{sec:mv-editing} and state-conditioned scene generation from Section~\ref{sec:state-generation}, the SFT mixture incorporates three auxiliary embodied sources listed in Table~\ref{tab:training-data}: single-view Qwen-Image-2.1 edits across the five robot datasets; depth-conditioned multi-view generation following U0~\cite{xiaomi_u0_source} on AgiBotWorld-Beta~\cite{agibot2025colosseo}, GenieSim~\cite{yin2026geniesim30}, InternData-A1~\cite{tian2026interndata}, Open X-Embodiment~\cite{oxe2024}, in-house dual-arm recordings, DL3DV-10K~\cite{ling2024dl3dv}, and ScanNet++~\cite{yeshwanth2023scannetpp}; and 6-DoF camera-view editing combining 3DGS-rendered ScanNet++ triplets with pose-annotated frame pairs from GOKU-2M~\cite{liang2026goku}. General T2I and X2I corpora provide text-to-image synthesis, instruction editing, and subject-driven generation. All sources are packed into 8K-token sequences and trained for 10,000 steps at a global batch size of 1,024; optimization details appear in Appendix~\ref{app:implementation}.
\begin{table}[t]
\centering
\small
\caption{Supervised fine-tuning and GRPO training corpora of \ShortOurs{}.}
\label{tab:training-data}
\begin{tabularx}{\linewidth}{@{}lY>{\centering\arraybackslash}p{2cm}@{}}
\toprule
Task & Source & Samples \\
\midrule
\multicolumn{3}{@{}l}{\textit{Supervised fine-tuning}} \\
Multi-view editing & AgiBotWorld-Beta~\cite{agibot2025colosseo} & 643K \\
 & Galaxea Open-World~\cite{jiang2025galaxea} & 13.3K \\
 & GenieSim~3.0~\cite{yin2026geniesim30} (recorded data) & 453K \\
 & GenieSim~3.0 (simulation) & 19.6M \\
 & InternData-A1~\cite{tian2026interndata} & 1.32M \\
 & RoboCOIN~\cite{wu2025robocoin} & 188K \\
\addlinespace[3pt]
Single-view editing & AgiBotWorld-Beta & 848K \\
 & Galaxea Open-World & 15.9K \\
 & GenieSim~3.0 & 580K \\
 & InternData-A1 & 1.24M \\
 & RoboCOIN & 184K \\
\addlinespace[3pt]
Depth-conditioned multi-view generation & AgiBotWorld-Beta & 313K \\
 & GenieSim & 87.5K \\
 & InternData-A1 & 175K \\
 & Open X-Embodiment~\cite{oxe2024} & 182K \\
 & Private in-house dual-arm robot data & 30.5K \\
 & DL3DV-10K~\cite{ling2024dl3dv} & 103K \\
 & ScanNet++~\cite{yeshwanth2023scannetpp} & 9.85K \\
\addlinespace[3pt]
Camera-view editing & Goku~\cite{liang2026goku} & 4.47M \\
 & ScanNet++ & 6.12M \\
\addlinespace[3pt]
State-conditioned scene generation & AgiBotWorld-Beta & 1.12M \\
 & GenieSim & 464K \\
 & RoboCOIN & 81.4K \\
 & Private in-house dual-arm robot data & 318K \\
\addlinespace[3pt]
General T2I & Various sources & 5.40M \\
\addlinespace[3pt]
General X2I & Various sources & 2.42M \\
\midrule
\multicolumn{3}{@{}l}{\textit{Reinforcement learning}} \\
Multi-view editing & AgiBotWorld-Beta & 6.46K \\
 & Galaxea Open-World & 1.59K \\
 & GenieSim~3.0 (recorded data) & 2.51K \\
 & InternData-A1 & 4.68K \\
 & RoboCOIN & 0.76K \\
\bottomrule
\end{tabularx}
\end{table}

\begin{figure}[!t]
\centering
\includegraphics[width=0.7\linewidth]{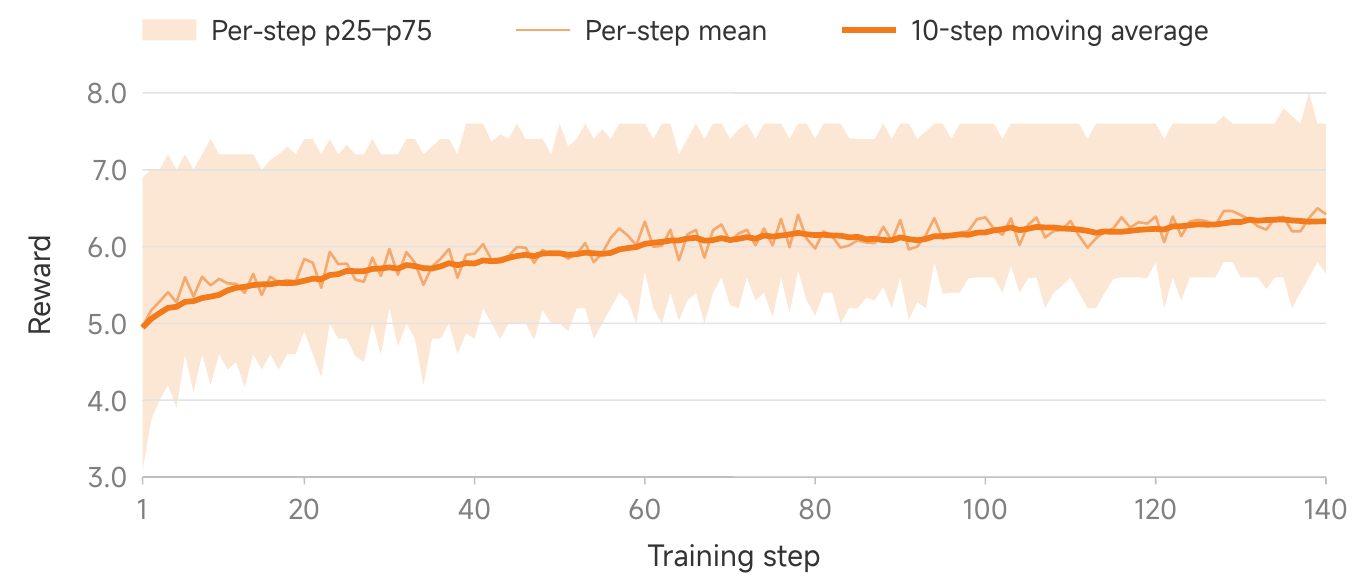}
\caption{Rollout reward progression during GRPO post-training from the SFT checkpoint at step~1. Light and dark curves plot the step mean and its 10-step trailing average; shaded bands span the interquartile range.}
\label{fig:rl-reward}
\end{figure}

\subsection{Reinforcement Learning for Multi-View Editing}
\label{sec:rl}
Starting from the final SFT checkpoint, we refine multi-view editing via Group Relative Policy Optimization~\cite{shao2024deepseekmath} using VLM-based multi-criteria rewards.

\paragraph{Prompts and rollouts.}
RL prompts comprise target-free three-view editing instructions sampled from the five robot datasets of Section~\ref{sec:mv-editing}, combining single-operation prompts with VLM-proposed and Gemini-verified compound instructions of two to four edits. Each prompt generates a group of eight rollouts under classifier-free guidance~\cite{ho2022classifier}, where the unconditional branch omits the edit instruction.

\paragraph{Reward.}
Gemini~4 Argon~\cite{google2026gemini4argon} scores each rollout from 1 to 10 given the source and generated view triplets $\mathcal I$ and $\mathcal I'$. Compound prompts are decomposed into atomic sub-instructions, each graded with an operation-specific rubric including a dedicated lighting rubric. Sub-instruction grades are averaged into an overall instruction-following score and combined with four scene-level criteria: unedited content preservation, multi-view consistency, image quality, and physical plausibility. To prevent trivial identity copying or partial execution, outputs nearly identical to $\mathcal I$ or missing any sub-instruction receive the minimum score of 1 across affected terms. The five criterion scores are combined into a scalar rollout reward $R$ via a weighted average whose weights sum to one and place the largest weight on instruction following.

\paragraph{Optimization.}
Group-normalized advantages drive clipped GRPO updates with a low-variance KL penalty toward the SFT reference policy over 130 steps, yielding the steady reward progression in Figure~\ref{fig:rl-reward}.

\subsection{\ScanAR{}: Row-Parallel Autoregressive Decoding}
\label{sec:scanar}
Standard raster autoregressive decoding requires $VHW$ sequential steps across $V$ token grids of size $H\times W$. \ScanAR{}~\cite{qu2026scanar} reduces visual decoding depth from $HW$ to $H+W$ per image by decoding the first row token by token and predicting each subsequent row in a single parallel step conditioned on all rows above it. The Transformer backbone, vocabulary, and output head remain unchanged without added parameters, while text and control tokens retain standard causal decoding.

\begin{figure}[t]
\centering
\begin{minipage}[b]{0.42\linewidth}
\centering
\includegraphics[width=\linewidth]{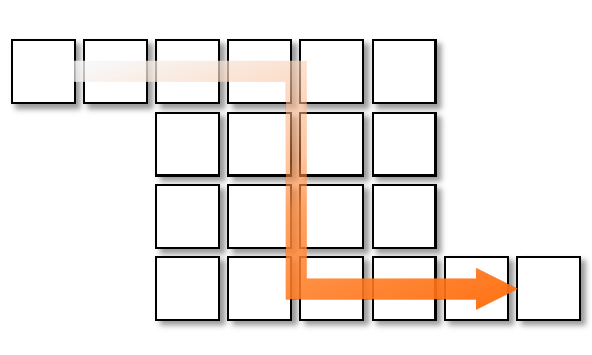}\\[2pt]
{\small (a) Decoding schedule}
\end{minipage}
\hfill
\begin{minipage}[b]{0.5\linewidth}
\centering
\includegraphics[width=\linewidth]{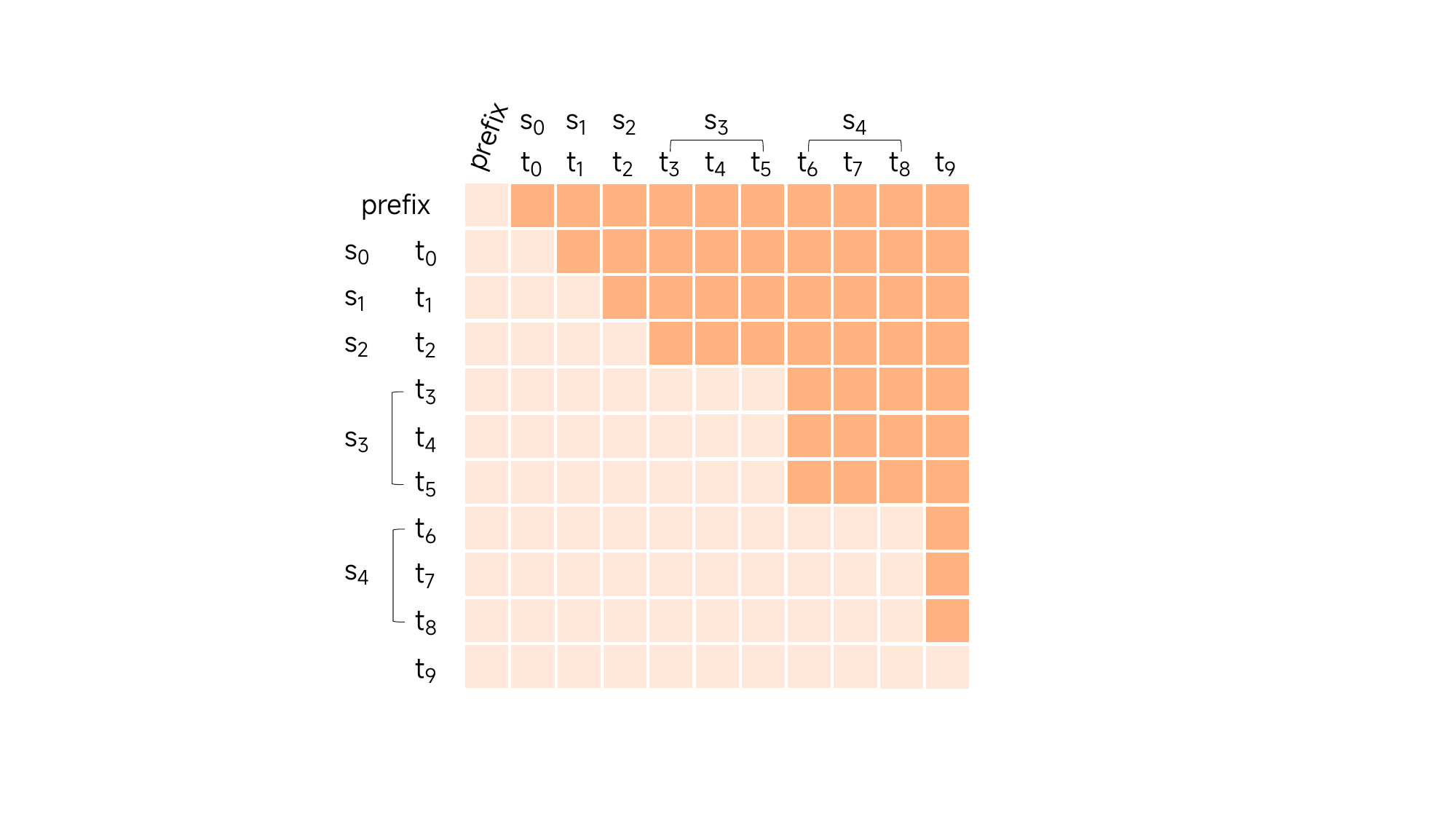}\\[2pt]
{\small (b) Training visibility}
\end{minipage}
\caption{\ScanAR{} on a single image block. (a)~The first row is decoded causally and each subsequent row is predicted in one parallel step. (b)~Attention visibility on a $3\times3$ grid, where dark cells are masked: first-row tokens $t_0$--$t_2$ are causal, later rows $t_3$--$t_5$ and $t_6$--$t_8$ attend to the prefix, all prior rows, and their own row, and trailing nonvisual token $t_9$ resumes causal attention.}
\label{fig:scanar}
\end{figure}

\paragraph{Decoding schedule.}
Within a single view, indexing visual tokens by row $r\in\{1,\ldots,H\}$ and column $c\in\{1,\ldots,W\}$, \ScanAR{} assigns token $z_{r,c}$ to decoding step
\begin{equation}
\sigma(r,c)=
\begin{cases}
c, & r=1,\\
W+r-1, & r>1,
\end{cases}
\label{eq:scanar-step}
\end{equation}
as illustrated in Figure~\ref{fig:scanar}(a). Let $\phi$ denote the \ScanAR{} parameters adapted from $\theta$. Conditioned on a multimodal prefix $C$ such as $C_{\mathrm{edit}}$ or $C_{\mathrm{gen}}$, the joint distribution across $V$ views $Z=(Z^{(1)},\ldots,Z^{(V)})$ with $Z^{(v)}=(z^{(v)}_{r,c})_{r,c}$ factorizes as
\begin{equation}
p_{\phi}^{\mathrm{scan}}(Z\mid C)=
\prod_{v=1}^{V}
\Bigg[
\prod_{c=1}^{W} p_{\phi}\!\left(z^{(v)}_{1,c}\mid C,Z^{(<v)},z^{(v)}_{1,<c}\right)
\prod_{r=2}^{H}\prod_{c=1}^{W}
p_{\phi}\!\left(z^{(v)}_{r,c}\mid C,Z^{(<v)},Z^{(v)}_{<r,:}\right)
\Bigg],
\label{eq:scanar}
\end{equation}
where $Z^{(<v)}$ denotes completed preceding views, $z^{(v)}_{1,<c}$ the preceding tokens in row~1, and $Z^{(v)}_{<r,:}$ all rows above row $r$ in view $v$. Tokens within row $r>1$ are conditionally independent given $C$, $Z^{(<v)}$, and $Z^{(v)}_{<r,:}$: each token drops only same-row leftward context while retaining full visibility over all preceding rows, and post-training directly on this factorization preserves generation fidelity in Section~\ref{sec:exp-scanar}.

\paragraph{Predecessor states and first-row commit.}
Within each view, every visual token $z_{r,c}$ is predicted by the shared output head from a predecessor hidden state $\tilde h_{r,c}$. Denote by $h^{\mathrm{causal}}_{\mathrm{pref}}$ the final prefix state, by $h^{\mathrm{causal}}_{1,c}$ the causal state of first-row token $z_{1,c}$, and by $\bar h_{r,c}$ the state at $(r,c)$ under full within-row attention:
\begin{equation}
\tilde h_{r,c}=
\begin{cases}
h^{\mathrm{causal}}_{\mathrm{pref}}, & r=1,\ c=1,\\
h^{\mathrm{causal}}_{1,c-1}, & r=1,\ c>1,\\
\bar h_{r-1,c}, & r>1.
\end{cases}
\label{eq:scanar-pred}
\end{equation}
Column $c$ of row $r>1$ is thus predicted from column $c$ of row $r-1$ without introducing extra query tokens or altering positional embeddings. Because causal first-row states $h^{\mathrm{causal}}_{1,:}$ lack rightward within-row context, \ScanAR{} executes a single non-sampling commit pass after sampling row~1 to reprocess that row with bidirectional within-row attention and obtain $\bar h_{1,:}$. Subsequent rows require no separate commit pass because feeding each sampled row with full within-row attention directly produces $\bar h_{r,:}$ for predicting row $r+1$.

\begin{figure}[h]
\centering
\includegraphics[width=\linewidth]{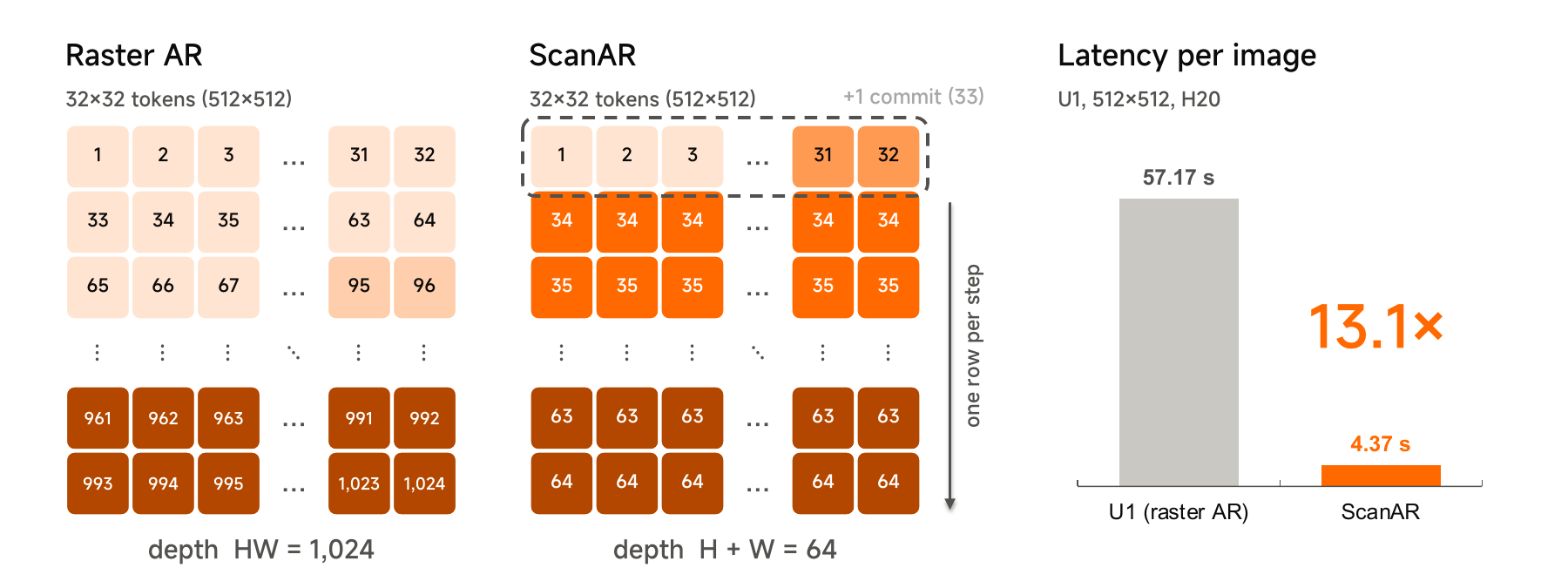}
\caption{Comparison of raster AR and \ScanAR{} on a $32\times32$ token grid for $512\times512$ synthesis. Raster AR executes $1{,}024$ sequential steps, whereas \ScanAR{} uses $32$ causal steps, one commit pass (step 33), and $31$ parallel row steps, cutting single-image H20 latency from $57.17\,$s to $4.37\,$s.}
\label{fig:scanar-efficiency}
\end{figure}

\paragraph{Training.}
For query and key sequence indices $i$ and $j$, let $\mathcal{S}_r$ denote the sequence indices of visual row $r$ within an image block and $b_r=\min\mathcal{S}_r$ its starting index; the attention visibility set is
\begin{equation}
\mathcal{V}(i)=
\begin{cases}
\{j\mid j\le i\}, & i \text{ nonvisual or } i\in \mathcal{S}_1,\\
\{j\mid j<b_r\}\cup \mathcal{S}_r, & i\in \mathcal{S}_r,\ r>1,
\end{cases}
\label{eq:scanar-mask}
\end{equation}
matching Figure~\ref{fig:scanar}(b). To compute committed states $\bar h_{1,:}$ in a single training pass, an un-targeted copy of row~1 sharing its token and position IDs is appended with full within-row attention while remaining invisible to original sequence positions. Visual positions optimize cross-entropy on vocabulary logits $\ell_{r,c}$ projected from $\tilde h_{r,c}$,
\begin{equation}
\mathcal{L}_{\mathrm{vis}}=-\frac{1}{HW}\sum_{r=1}^{H}\sum_{c=1}^{W}\log \operatorname{softmax}(\ell_{r,c})_{z_{r,c}},
\end{equation}
alongside standard causal cross-entropy $\mathcal{L}_{\mathrm{txt/ctrl}}$ on text and control tokens and an optional annealed distillation term toward the frozen tokenwise teacher $\theta$:
\begin{equation}
\mathcal{L}=\mathcal{L}_{\mathrm{vis}}+\lambda_{\mathrm{txt}}\mathcal{L}_{\mathrm{txt/ctrl}}+\lambda_{\mathrm{KL}}\,\tau^2\,\mathrm{KL}\!\left(p_{\theta,\tau}^{\mathrm{AR}}\,\|\,p_{\phi,\tau}^{\mathrm{scan}}\right),
\end{equation}
where $\lambda_{\mathrm{txt}}$ and the annealed schedule weight $\lambda_{\mathrm{KL}}$ balance the auxiliary terms, and $p_{\theta,\tau}^{\mathrm{AR}}$ and $p_{\phi,\tau}^{\mathrm{scan}}$ denote teacher and student visual-token distributions softened at temperature $\tau>0$.

\paragraph{Inference and decoding cost.}
Inference follows the append-only KV-cache procedure below and resumes standard causal decoding after each image block.

\begin{tcolorbox}[title={\ScanAR{} decoding of one image block},colback=gray!3,colframe=gray!45]
\small
\textbf{Input:} KV cache of multimodal prefix $C$ and completed earlier views; grid size $H\times W$.
\begin{enumerate}
\item \textbf{First row:} Sample $z_{1,1},\ldots,z_{1,W}$ causally in $W$ steps, appending each KV pair to the cache.
\item \textbf{Commit:} Reprocess the $W$ first-row tokens in one pass with full within-row attention to obtain $\bar h_{1,:}$, then discard the temporary commit KV.
\item \textbf{Later rows:} For $r=2,\ldots,H$, sample all $W$ tokens of row $r$ in parallel from $\bar h_{r-1,:}$ and run one forward pass with full within-row attention to obtain $\bar h_{r,:}$ and append row $r$ to the cache.
\item \textbf{Resume:} Continue causal decoding of subsequent text or control tokens over the same cache.
\end{enumerate}
Completed token grids are decoded to RGB images by the visual decoder $D$.
\end{tcolorbox}

Across $V$ views, visual decoding requires $V(H+W)$ passes, or $64$ steps rather than $1{,}024$ per $32\times32$ grid. Because each row step processes $W$ queries simultaneously and prompt prefill and VQ decoding remain unchanged, wall-clock speedup is slightly below the step-count ratio, as quantified in Figure~\ref{fig:scanar-efficiency} and Section~\ref{sec:exp-scanar}.

\subsection{Editing as Policy-Training Augmentation}
\label{sec:augmentation}
Given recorded trajectories $\mathcal D=\{(\mathcal I_t,s_t,a_t)\}_{t=1}^{T}$ of horizon $T$ with proprioceptive states $s_t$ and actions $a_t$, offline \ShortOurs{} editing synthesizes edited multi-view observations $\mathcal I'_t$ to form augmented training tuples $(\mathcal I'_t,s_t,a_t)$ without collecting new demonstrations or running a generative model at deployment. During policy training, each frame substitutes $\mathcal I'_t$ for $\mathcal I_t$ with probability $p_{\mathrm{aug}}\in[0,1]$. Retaining the original action labels $a_t$ requires edits that preserve robot pose, contact geometry, and task semantics: changing backgrounds, workspace materials, illumination, task-object surface appearance, or non-obstructing clutter keeps $a_t$ valid, whereas moving or removing manipulated targets would invalidate recorded actions and is excluded from unchanged-label augmentation. Sections~\ref{sec:exp-sim} and~\ref{sec:exp-robot} evaluate co-training on original and \ShortOurs-edited observations in simulation and on physical robots.

\FloatBarrier

\section{Experiments}
\label{sec:experiments}

Section~\ref{sec:exp-scene-generation} first evaluates the co-trained state-conditioned scene generation capability on its own to verify that \ShortOurs{} captures arm configurations and head--wrist camera geometry without source images. The remaining experiments form a connected evaluation pipeline around multi-view editing: Section~\ref{sec:exp-editing} benchmarks editing quality across 336 test cases against nine general image editors, Sections~\ref{sec:exp-sim} and~\ref{sec:exp-robot} test whether offline edited observations improve policy generalization across 12 simulated RoboDojo tasks and five real-robot manipulation tasks, and Section~\ref{sec:exp-scanar} measures the latency--quality tradeoff of \ScanAR{}.

\subsection{Experimental Setup}
\label{sec:exp-setup}

\paragraph{Model and training.}
\ShortOurs{} is post-trained for 10,000 steps at a global batch size of 1,024 packed 8K-token sequences across embodied multi-view editing, state-conditioned scene generation, general T2I, and general X2I, followed by 130 GRPO updates with eight rollouts per prompt. The \ScanAR{} model adapts the final \ShortOurs{} checkpoint for 3,000 full-parameter steps without adding parameters. Appendix~\ref{app:implementation} lists full hyperparameters.

\paragraph{Evaluation overview.}
Scene generation is first compared qualitatively against GPT-Image-2.5-Sunburst under matched descriptions and recorded robot states. Multi-view editing is then evaluated on 336 three-view cases from seven robot datasets using Gemini~4 Argon~\cite{google2026gemini4argon} rubrics detailed in Appendix~\ref{app:evaluation}. Building on offline \ShortOurs{} edits, downstream policy experiments post-train \texttt{Xiaomi-Robotics-1}~\cite{xiaomi2026robotics1} with and without \ShortOurs-edited views across 12 simulated tasks in RoboDojo~\cite{chen2026robodojo} and five physical tasks under matched camera rigs and embodiments.

\subsection{Embodied Scene Generation}
\label{sec:exp-scene-generation}

\begin{figure}[tbp]
\centering
\includegraphics[width=\linewidth]{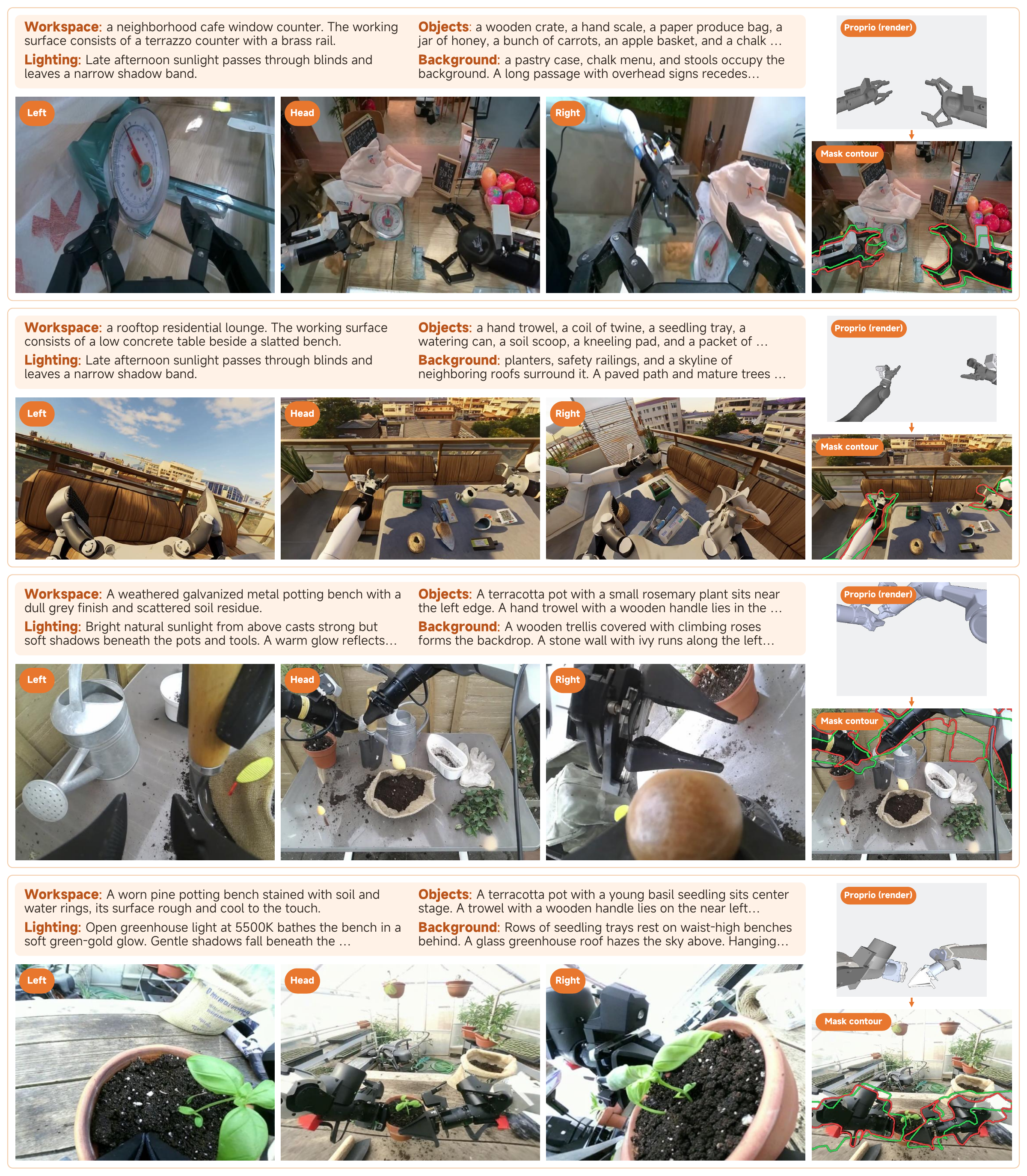}
\caption{State-conditioned multi-view scene generation with \ShortOurs{}. Each panel shows the truncated four-field scene description at top, synthesized left-wrist, head, and right-wrist views on the left, and a MuJoCo visualization of the JSON input state on the right. Bottom-right overlays compare the rendered state silhouette in green against the segmented generated arm contour in red.}
\label{fig:scene-generation}
\end{figure}

\paragraph{Qualitative results.}
Before turning to the editing pipeline, we verify that joint training equips \ShortOurs{} to synthesize geometrically coherent robot observations directly from proprioception and text. Figure~\ref{fig:scene-generation} shows synchronized head and wrist views synthesized by \ShortOurs{} from structured four-field descriptions and JSON proprioception. Across diverse environments such as the potting bench and greenhouse, generated images follow the specified surfaces, objects, lighting, and backgrounds while maintaining geometric coherence across viewpoints: when both grippers flank the basil seedling in the head view, both wrist cameras capture the pot at close range from their respective mounting angles. MuJoCo arm projections overlaid on segmented generated arms align closely around wrists and grippers; minor residual offsets stem from slight head-camera extrinsic variations across training recordings of the same embodiment, which are mitigated by the clustering and mask-overlap filter in Section~\ref{sec:state-generation}.

\begin{figure}[tbp]
\centering
\includegraphics[width=\linewidth]{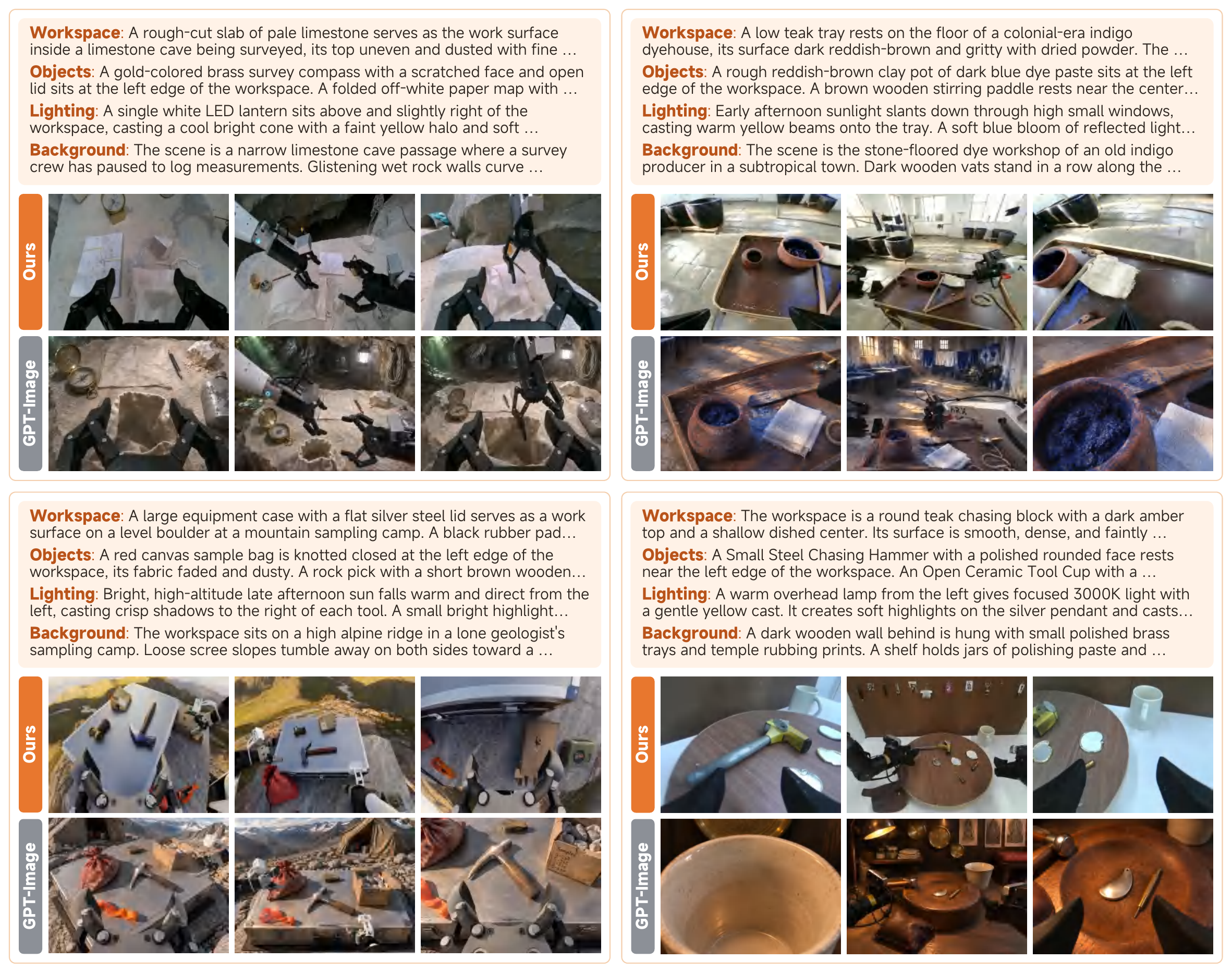}
\caption{Qualitative scene-generation comparison between \ShortOurs{} and GPT-Image-2.5-Sunburst across four descriptions. Rows show \ShortOurs{} above GPT-Image across left-wrist, head, and right-wrist columns, where GPT-Image receives recorded three-view reference frames to specify arm poses.}
\label{fig:scene-generation-gpt}
\end{figure}

\paragraph{Comparison with GPT-Image.}
Figure~\ref{fig:scene-generation-gpt} compares \ShortOurs{} against GPT-Image-2.5-Sunburst~\cite{openai2026gptimage25} on four shared scene descriptions, where \ShortOurs{} receives robot proprioception as JSON text. Because GPT-Image cannot condition on numerical proprioception, it is given the three real camera frames recorded at the corresponding robot state and instructed to preserve arm poses while generating the described scene. Although visually polished, GPT-Image outputs exhibit photographic lighting and framing unlike robot camera observations and fail to maintain cross-view consistency: in the alpine sampling camp, both GPT-Image wrist views look down onto the table like a head camera, whereas \ShortOurs{} renders the left-wrist view looking down onto the equipment-case lid and the right-wrist view viewing the side of the case at close range, matching the arm orientations visible in the head view.

\subsection{Embodied Multi-View Editing}
\label{sec:exp-editing}

With embodiment-aligned view synthesis verified, we turn to instruction-guided multi-view RGB editing, the core capability that feeds into our downstream policy evaluations in Sections~\ref{sec:exp-sim} and~\ref{sec:exp-robot}.

\paragraph{Benchmark and protocol.}
Our benchmark comprises 336 synchronized left-wrist, head, and right-wrist triplets paired with single-turn instructions across AgiBotWorld-Beta, Galaxea Open-World, GenieSim~3.0, InternData-A1, RoboCOIN, simulated RoboDojo data~\cite{chen2026robodojo}, and in-house dual-arm recordings. Test cases span six categories: appearance and lighting transfer, foreground replacement, background or workspace replacement, object addition, object removal, and object translation or rotation. Gemini~4 Argon~\cite{google2026gemini4argon} grades each output from 1 to 10 on instruction following, original preservation, and multi-view consistency, where consistency requires all views to agree on a single 3D scene relative to the source camera geometry. Category means are weighted equally to form criterion and overall averages.

\paragraph{Baselines.}
We compare against four closed-source models, namely Nano Banana~2.1~\cite{google2026nanobanana21}, GPT-Image-2.5-Sunburst~\cite{openai2026gptimage25}, Qwen-Image-3.0-Pro~\cite{alibaba2026qwenimage3pro}, and Seedream~5.0 Pro~\cite{bytedance2026seedream5pro}, alongside five open-source models: MiniMax-H3-Image~\cite{minimax2026h3image}, FLUX~3 Image Klein~\cite{bfl2026flux3klein}, Qwen-Image-2.1~\cite{wu2025qwenimage}, FIBO~2.0 Dev~\cite{gutflaish2025fibo}, and HunyuanImage-3.0-Instruct~\cite{hunyuan2025image3}. Single-image baselines edit vertically stacked three-view composites with an added cross-view consistency prompt before splitting back into individual views, whereas \ShortOurs{} processes the three views natively. Three provider-refused cases across closed-source APIs are omitted from those models' means.

\begin{figure}[t]
\centering
\includegraphics[width=\linewidth]{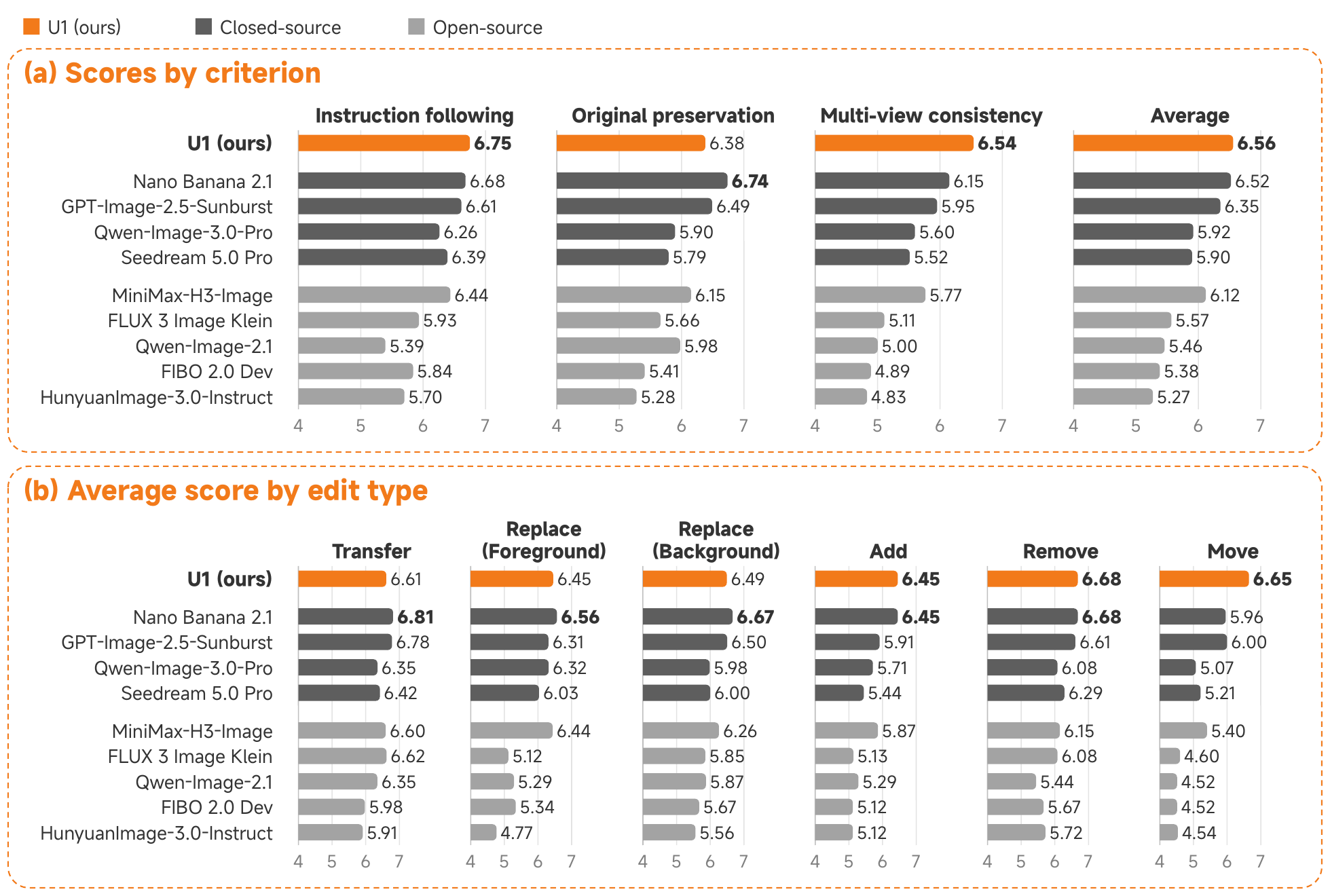}
\caption{Multi-view editing benchmark results across 336 cases graded by Gemini~4 Argon on a 1--10 scale. (a)~Category-weighted instruction following, original preservation, multi-view consistency, and overall average. (b)~Mean score per edit category, with models ordered by overall average within each access group and column maxima in bold.}
\label{fig:editing-scores}
\end{figure}

\paragraph{Quantitative results.}
As reported in Figure~\ref{fig:editing-scores} and Tables~\ref{tab:editing-overall} and~\ref{tab:editing-categories}, \ShortOurs{} achieves the highest overall score at $6.56$, edging out Nano Banana~2.1 at $6.52$ and outperforming GPT-Image-2.5-Sunburst and every open-source baseline by a clear margin. Its advantage comes from leading both instruction following and multi-view consistency, reaching $6.54$ in consistency compared with $6.15$ for Nano Banana~2.1, whereas the two strongest closed-source editors retain slightly higher unedited pixel preservation. Across operations, \ShortOurs{} establishes its largest lead on spatial movement, where relocated objects must project consistently across distinct camera frustums, while tying Nano Banana~2.1 on addition and removal and trailing slightly on appearance transfer and replacement. Because all scores derive from a single VLM judge, small gaps of a few hundredths should be interpreted cautiously. Comparing the final model with its SFT initialization in the bottom rows of Tables~\ref{tab:editing-overall} and~\ref{tab:editing-categories} confirms that GRPO improves every criterion and every edit category, with the sharpest gains on foreground replacement and object addition.

\begin{table}[t]
\centering
\small
\caption{Overall multi-view editing scores across 336 benchmark cases graded by Gemini~4 Argon~\cite{google2026gemini4argon} from 1 to 10 on instruction following (IF), original preservation (OP), and multi-view consistency (MVC). Scores weight the six categories of Table~\ref{tab:editing-categories} equally; column maxima are in bold.}
\label{tab:editing-overall}
\begin{tabular}{@{}llcccc@{}}
\toprule
Method & Access & IF \up & OP \up & MVC \up & Avg.\ \up \\
\midrule
Nano Banana 2.1~\cite{google2026nanobanana21} & Closed & 6.68 & \textbf{6.74} & 6.15 & 6.52 \\
GPT-Image-2.5-Sunburst~\cite{openai2026gptimage25} & Closed & 6.61 & 6.49 & 5.95 & 6.35 \\
Qwen-Image-3.0-Pro~\cite{alibaba2026qwenimage3pro} & Closed & 6.26 & 5.90 & 5.60 & 5.92 \\
Seedream 5.0 Pro~\cite{bytedance2026seedream5pro} & Closed & 6.39 & 5.79 & 5.52 & 5.90 \\
\midrule
MiniMax-H3-Image~\cite{minimax2026h3image} & Open & 6.44 & 6.15 & 5.77 & 6.12 \\
FLUX 3 Image Klein~\cite{bfl2026flux3klein} & Open & 5.93 & 5.66 & 5.11 & 5.57 \\
Qwen-Image-2.1~\cite{wu2025qwenimage} & Open & 5.39 & 5.98 & 5.00 & 5.46 \\
FIBO 2.0 Dev~\cite{gutflaish2025fibo} & Open & 5.84 & 5.41 & 4.89 & 5.38 \\
HunyuanImage-3.0-Instruct~\cite{hunyuan2025image3} & Open & 5.70 & 5.28 & 4.83 & 5.27 \\
\midrule
\ShortOurs & Open & \textbf{6.75} & 6.38 & \textbf{6.54} & \textbf{6.56} \\
\ShortOurs (SFT only) & -- & 6.60 & 6.18 & 6.32 & 6.37 \\
\bottomrule
\end{tabular}
\end{table}

\begin{table}[t]
\centering
\small
\caption{Per-category multi-view editing scores on the 336-case benchmark, averaged over instruction following, original preservation, and multi-view consistency. Header counts give test cases per category; column maxima are in bold.}
\label{tab:editing-categories}
\setlength{\tabcolsep}{4.5pt}
\begin{tabular}{@{}llcccccc@{}}
\toprule
 & & & \multicolumn{2}{c}{Replace} & & & \\
\cmidrule(lr){4-5}
Method & Access & Transfer & Foreground & Background & Add & Remove & Move \\
 & & (84) & (42) & (84) & (42) & (42) & (42) \\
\midrule
Nano Banana 2.1~\cite{google2026nanobanana21} & Closed & \textbf{6.81} & \textbf{6.56} & \textbf{6.67} & \textbf{6.45} & \textbf{6.68} & 5.96 \\
GPT-Image-2.5-Sunburst~\cite{openai2026gptimage25} & Closed & 6.78 & 6.31 & 6.50 & 5.91 & 6.61 & 6.00 \\
Qwen-Image-3.0-Pro~\cite{alibaba2026qwenimage3pro} & Closed & 6.35 & 6.32 & 5.98 & 5.71 & 6.08 & 5.07 \\
Seedream 5.0 Pro~\cite{bytedance2026seedream5pro} & Closed & 6.42 & 6.03 & 6.00 & 5.44 & 6.29 & 5.21 \\
\midrule
MiniMax-H3-Image~\cite{minimax2026h3image} & Open & 6.60 & 6.44 & 6.26 & 5.87 & 6.15 & 5.40 \\
FLUX 3 Image Klein~\cite{bfl2026flux3klein} & Open & 6.62 & 5.12 & 5.85 & 5.13 & 6.08 & 4.60 \\
Qwen-Image-2.1~\cite{wu2025qwenimage} & Open & 6.35 & 5.29 & 5.87 & 5.29 & 5.44 & 4.52 \\
FIBO 2.0 Dev~\cite{gutflaish2025fibo} & Open & 5.98 & 5.34 & 5.67 & 5.12 & 5.67 & 4.52 \\
HunyuanImage-3.0-Instruct~\cite{hunyuan2025image3} & Open & 5.91 & 4.77 & 5.56 & 5.12 & 5.72 & 4.54 \\
\midrule
\ShortOurs & Open & 6.61 & 6.45 & 6.49 & \textbf{6.45} & \textbf{6.68} & \textbf{6.65} \\
\ShortOurs (SFT only) & -- & 6.54 & 5.98 & 6.44 & 6.22 & 6.55 & 6.48 \\
\bottomrule
\end{tabular}
\end{table}

\begin{figure}[tbp]
\centering
\includegraphics[width=\linewidth]{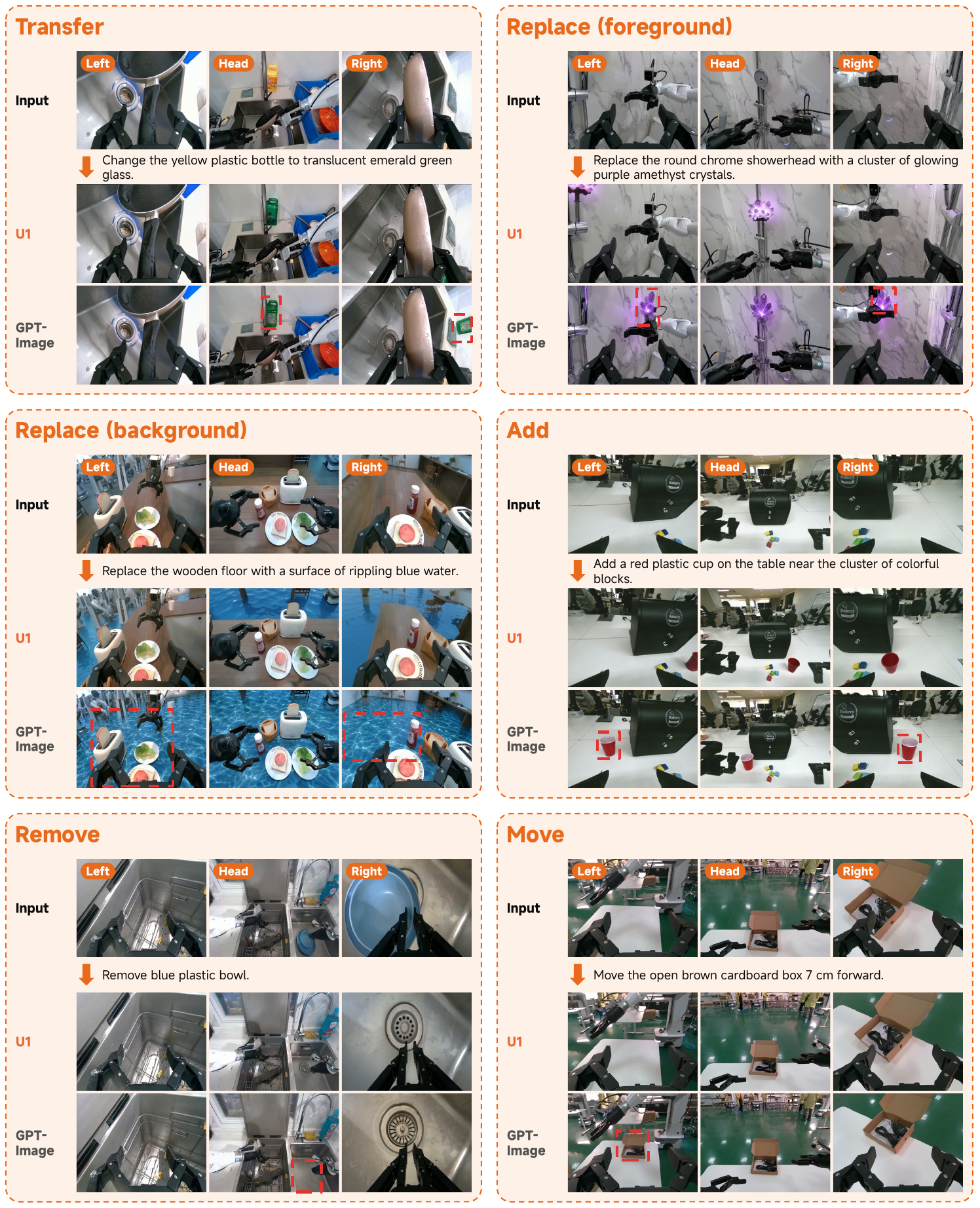}
\caption{Qualitative editing comparison with GPT-Image-2.5-Sunburst across left-wrist, head, and right-wrist views on six failure cases of the baseline. Red dashed boxes mark off-target spillover and cross-camera geometric contradictions in GPT-Image outputs, whereas \ShortOurs{} applies each edit consistently across viewpoints.}
\label{fig:editing-gallery}
\end{figure}

\begin{figure}[tbp]
\centering
\includegraphics[width=\linewidth]{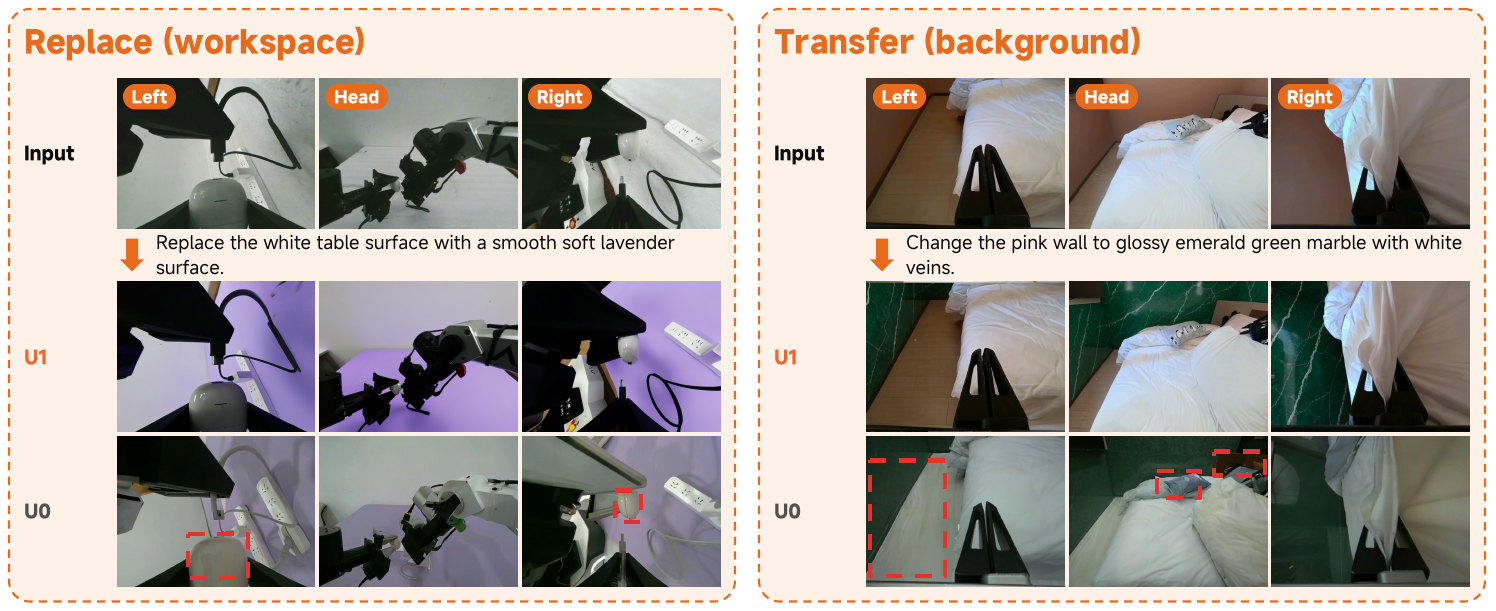}
\caption{Comparison of \ShortOurs{} and depth-guided U0~\cite{xiaomi_u0_source} on multi-view transfer across left-wrist, head, and right-wrist views. Red dashed boxes highlight source details lost by U0, including the earbud-case seam and charging port on the left and the floor color and pillow print on the right, which direct RGB conditioning in \ShortOurs{} preserves.}
\label{fig:editing-u0}
\end{figure}

\paragraph{Qualitative comparison.}
Figure~\ref{fig:editing-gallery} illustrates typical failure modes of GPT-Image-2.5-Sunburst: edits either spill onto unintended structures, such as turning both tabletop and floor into water or growing crystals on wrist cameras that never see the showerhead, or break 3D agreement across cameras by placing added cups at incompatible locations and hallucinating a sink drain in only one view. Generating views sequentially within one multimodal context lets \ShortOurs{} condition each view on all source views and previously decoded target views, keeping object identity and placement coherent. Figure~\ref{fig:editing-u0} contrasts \ShortOurs{} with depth-conditioned U0~\cite{xiaomi_u0_source}: lacking source RGB access, U0 smooths away the groove, lid seam, and charging port of a recolored earbud case and alters unedited floors and pillow prints, whereas direct RGB conditioning in \ShortOurs{} preserves fine geometric and textural details across views.

\begin{figure}[htbp]
  \centering
  \includegraphics[width=\textwidth]{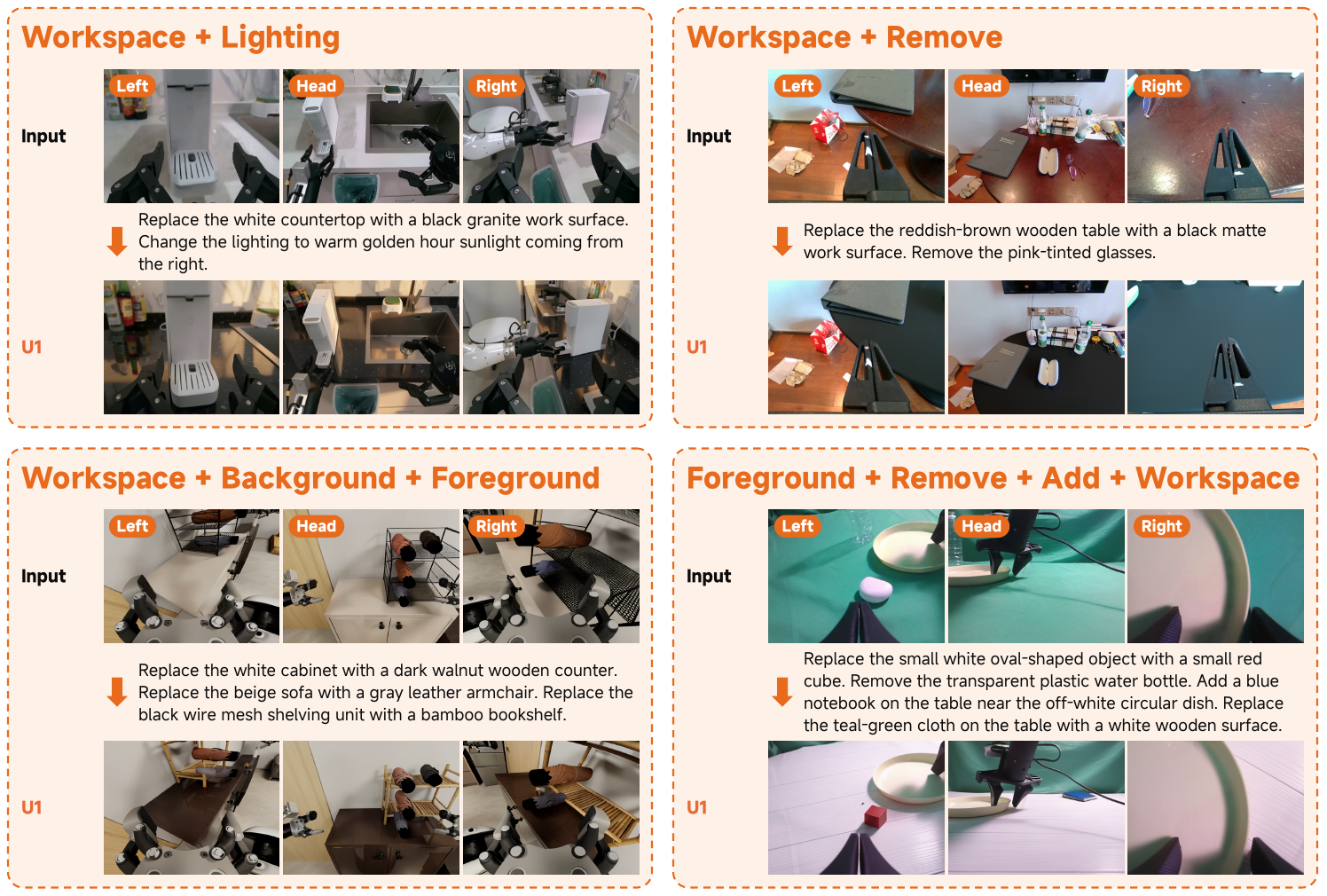}
  \caption{Single-pass multi-instruction editing with \ShortOurs{} across AgiBot World, Galaxea Open-World, GenieSim~3.0, and RoboCOIN. Each panel displays edit types and instructions above source and edited left-wrist, head, and right-wrist views, combining two to four operations while modifying only cameras whose frustums intersect each target.}
  \label{fig:multi-instruction-edit}
\end{figure}

\begin{figure}[htbp]
  \centering
  \includegraphics[width=\linewidth]{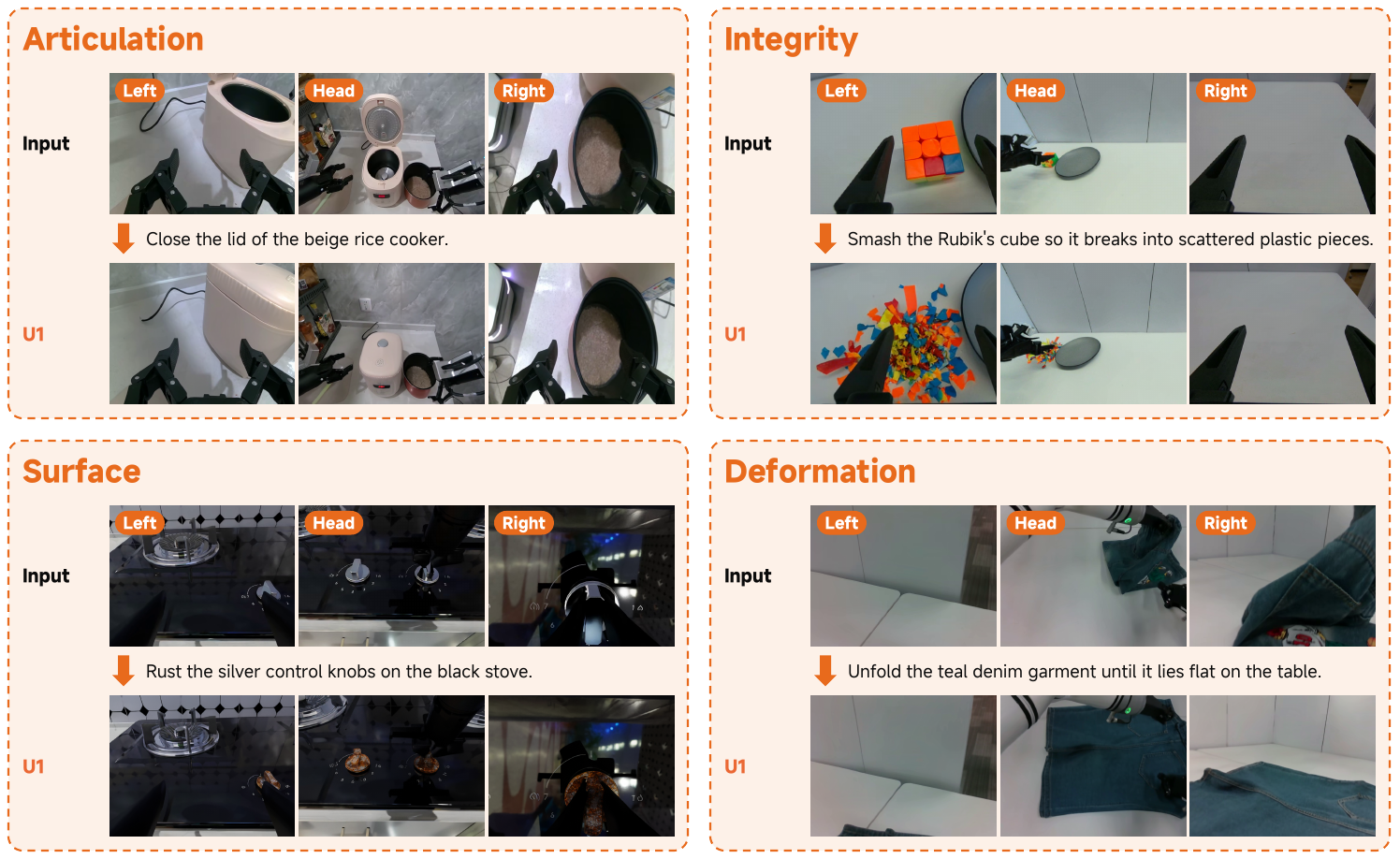}
  \caption{Open-instruction state editing with \ShortOurs{} across articulation, integrity, surface material, and cloth deformation. Columns show left-wrist, head, and right-wrist views before and after editing; views whose fields of view exclude the target object remain unchanged.}
  \label{fig:open-instruction-edit}
\end{figure}

\paragraph{Multi-instruction and open-instruction editing.}
Figures~\ref{fig:multi-instruction-edit} and~\ref{fig:open-instruction-edit} test \ShortOurs{} beyond single atomic operations. In Figure~\ref{fig:multi-instruction-edit}, single-pass prompts combine two to four heterogeneous edits across public datasets, such as simultaneously replacing a tablecloth, removing a bottle, adding a notebook, and replacing a foreground item on RoboCOIN. Each sub-edit takes effect in all cameras that observe its target while leaving occluded views and neighboring surfaces, such as the teal backdrop behind a replaced teal tablecloth, untouched. Figure~\ref{fig:open-instruction-edit} extends editing to free-form state transformations covering articulation, structural integrity, surface weathering, and cloth deformation: closing a rice-cooker lid, shattering a Rubik's cube, rusting stove knobs, or unfolding denim shorts updates geometry and appearance consistently across head and wrist views without disturbing views aimed elsewhere.

\FloatBarrier
\subsection{Simulation Generalization on RoboDojo}
\label{sec:exp-sim}

RoboDojo~\cite{chen2026robodojo} organizes its 42 simulation tasks into five capability dimensions, among which only the Generalization dimension defines paired Clean and randomized out-of-distribution Random test environments. To avoid task selection bias, we evaluate every task in this official 12-task Generalization suite on a bimanual ARX-X5 robot in Isaac Sim, spanning rigid stacking and packing, fluid pouring, deformable cloth folding, articulated manipulation, non-prehensile pushing, and bimanual tool sweeping.

\paragraph{Setup.}
We jointly post-train matched \texttt{Xiaomi-Robotics-1} policies, denoted \texttt{XR-1}~\cite{xiaomi2026robotics1}, across all 12 tasks from the official demonstrations. \textbf{Base} trains solely on recorded three-view camera streams, whereas \textbf{Aug} substitutes synchronized \ShortOurs-edited views at probability $p_{\mathrm{aug}}=0.5$ covering background replacement, workspace replacement, shape-preserving object transfer, lighting changes, and distractor addition. Both policies are evaluated on the training-matched \textbf{Clean} split and the compositional \textbf{Random} split, which simultaneously varies room geometry, surface materials, illumination, unseen task assets, and tabletop clutter; optimization settings, augmentation rules, and rollout protocols appear in Appendix~\ref{app:sim}.

\begin{figure}[tbp]
\centering
\includegraphics[width=\linewidth]{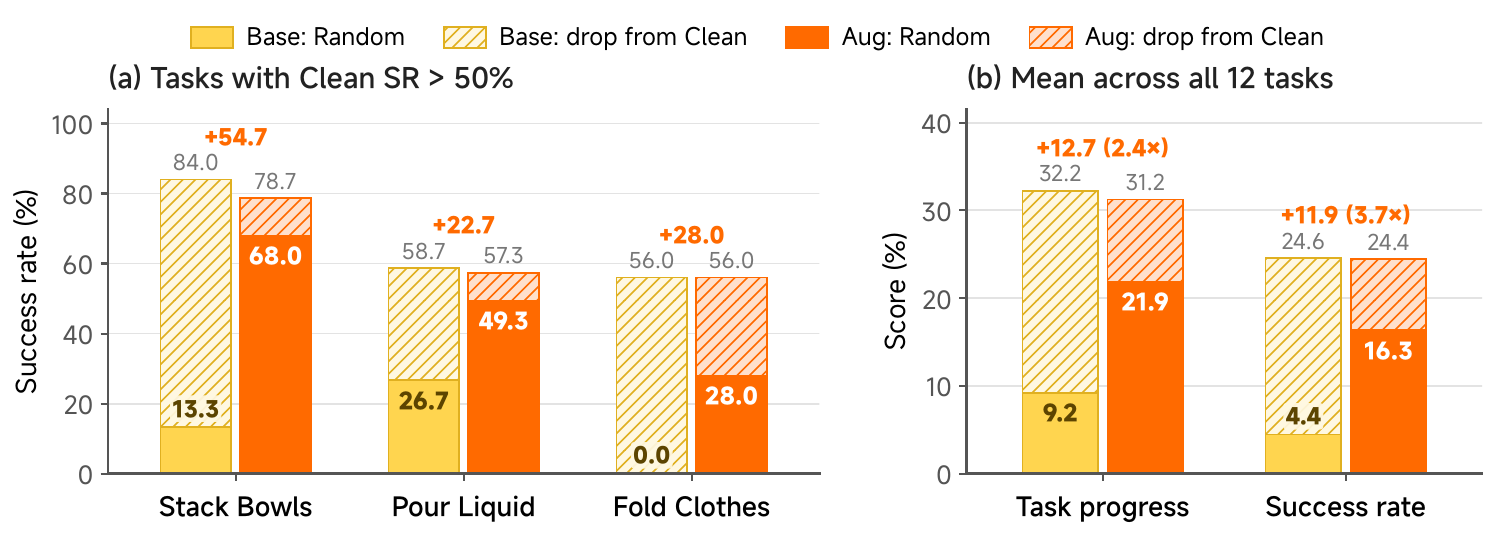}
\caption{Simulation evaluation of Base and Aug on the RoboDojo generalization suite across Clean and Random splits. \textbf{(a)}~Full-task success rate on the three tasks exceeding $50\%$ Clean success. \textbf{(b)}~Equal-weight 12-task mean task progress and success rate. Solid bars show Random performance, hatched extensions reach Clean performance, grey numbers report Clean scores, and orange numbers indicate Random gains of Aug over Base.}
\label{fig:sim-generalization}
\end{figure}

\paragraph{Results.}
Figure~\ref{fig:sim-generalization} summarizes performance on mastered tasks alongside the 12-task benchmark averages, with complete per-task scores in Appendix Table~\ref{tab:sim-generalization}. Under joint multi-task training from limited demonstrations, baseline competence varies substantially across the suite. Isolating the three tasks whose Clean success exceeds $50\%$ in Figure~\ref{fig:sim-generalization}a, namely Stack Bowls, Pour Liquid into Cup, and Fold Clothes across rigid, fluid, and deformable regimes, separates visual distribution shift from underlying motor-learning limits. On these tasks that can be regarded as mastered in-domain, moving to Random scenes causes a sharp drop in Base success, including complete failure on Fold Clothes. Incorporating \ShortOurs-edited observations recovers substantial out-of-distribution success across all three tasks while largely preserving Clean success. Averaged equally across all 12 tasks in Figure~\ref{fig:sim-generalization}b, \ShortOurs{} augmentation raises mean Random success from $4.4\%$ to $16.3\%$ and more than doubles mean stage-wise progress while keeping Clean performance comparable, improving Random progress on every task where either policy achieves non-zero credit.

\FloatBarrier
\subsection{Real-Robot Generalization with Edited Demonstrations}
\label{sec:exp-robot}

\begin{figure}[tbp]
\centering
\includegraphics[width=\linewidth]{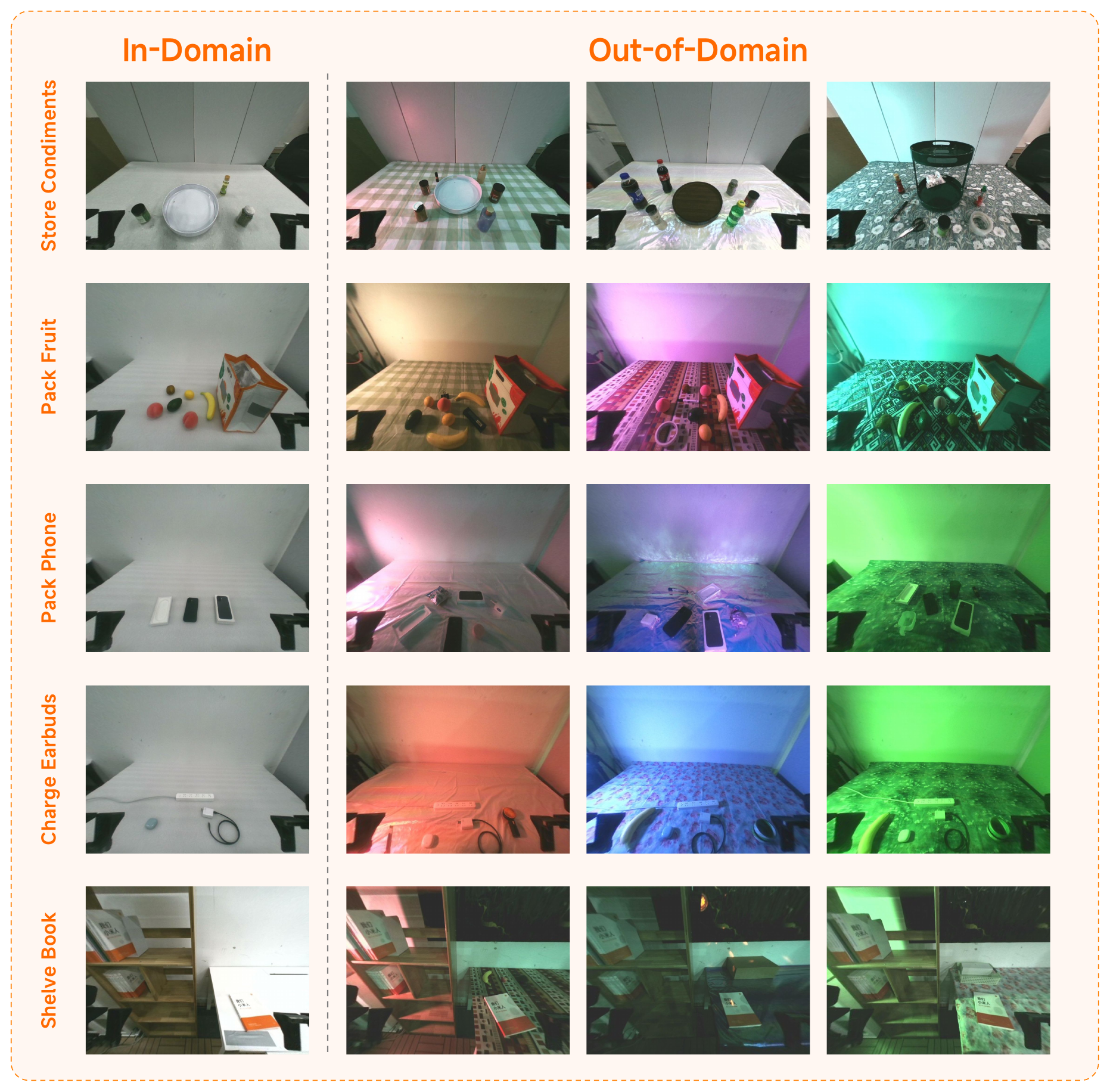}
\caption{Head-camera evaluation scenes across the five bimanual real-robot tasks, showing one in-distribution layout on the left and three compositional out-of-distribution layouts on the right varying tablecloths, distractors, and illumination under matched object placements.}
\label{fig:real_settings_layouts}
\end{figure}

We next evaluate whether offline \ShortOurs{} augmentation transfers to physical bimanual manipulation by comparing matched \texttt{XR-1} policies trained without and with edited demonstrations across five real-world tasks under in-distribution and compositional out-of-distribution scenes shown in Figure~\ref{fig:real_settings_layouts}.

\paragraph{Tasks and platforms.}
The five tasks span three manipulation regimes:
\begin{itemize}
    \item \textbf{Multi-object pick-and-place.} Store Condiments and Pack Fruit sequentially place three bottles into an organizer and six fruits into a bag amid clutter, testing target selection and distractor rejection across repeated grasps.
    \item \textbf{Dexterous manipulation.} Pack Phone seats a phone into a tight box and closes its lid, while Charge Earbuds plugs in an adapter, reorients an earbud case, and inserts a charging cable into its narrow port.
    \item \textbf{Mobile manipulation.} Shelve Book coordinates a wheeled bimanual platform with a vertical waist and mobile base to stabilize, hand over, and shelve a book upright under continuous camera motion.
\end{itemize}
The first four tasks use a fixed-base bimanual ARX robot, and Shelve Book adds a 1-DoF waist and 3-DoF base; both platforms consume proprioception and undistorted RGB triplets from head and dual-wrist fisheye cameras.

\paragraph{Training and evaluation protocol.}
For each task, Base and Aug share identical architecture, initialization, and optimization over 10K steps at batch size 384 on 1--8 hours of demonstrations. Base trains solely on recorded trajectories, whereas Aug replaces synchronized three-view frames with offline \ShortOurs{} edits of backgrounds, tablecloths, lighting, and distractors at probability $p_{\mathrm{aug}}=0.5$ without relabeling actions or adding inference cost. Each policy runs three rollouts per task in one in-distribution layout and three compositional out-of-distribution layouts combining unseen tablecloths, colored or projected lighting, and household distractors, totaling 120 physical trials. Appendix~\ref{app:robot} and Table~\ref{tab:robot-tasks} define the $K$ stage milestones per task used to compute normalized progress and full-task success rate, where grasping any distractor halts further credit.

\begin{figure}[tbp]
\centering
\includegraphics[width=\linewidth]{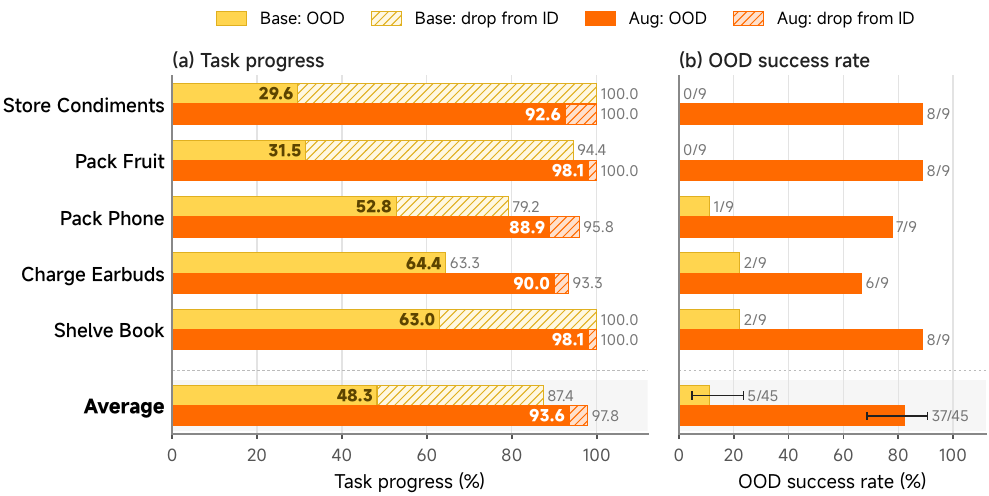}
\caption{Real-robot evaluation of Base and Aug across five manipulation tasks, weighted equally in the average. \textbf{(a)}~Normalized task progress, where solid bars show mean OOD progress and hatched extensions indicate ID progress whenever ID exceeds OOD. \textbf{(b)}~OOD success rate with trial counts and $95\%$ Wilson confidence intervals on the pooled average.}
\label{fig:robot-generalization}
\end{figure}

\begin{table}[tbp]
\centering
\small
\caption{Real-robot evaluation of Base and Aug across five bimanual tasks over 120 total rollouts, reporting full-task success rate (SR), milestone progress (Prog) normalized by the $K$ stages per task, and gains $\Delta$ of Aug over Base. OOD pools \textsc{OOD-1}--\textsc{OOD-3}, Overall pools all four layouts, and task averages weight all five tasks equally; best values per task and column are in bold.}
\label{tab:robot-generalization}
\setlength{\tabcolsep}{4.5pt}
\begin{tabular}{@{}l l c c c c c c@{}}
\toprule
\multirow{2}{*}{Task ($K$)} & \multirow{2}{*}{Policy} & \multicolumn{2}{c}{ID} & \multicolumn{2}{c}{OOD} & \multicolumn{2}{c}{Overall} \\
\cmidrule(lr){3-4}\cmidrule(lr){5-6}\cmidrule(lr){7-8}
& & SR (\%) \up & Prog (\%) \up & SR (\%) \up & Prog (\%) \up & SR (\%) \up & Prog (\%) \up \\
\midrule
\multirow{2}{*}{Store Condiments (3)}
  & Base & \textbf{100.0} (3/3) & \textbf{100.0} & 0.0 (0/9) & 29.6 & 25.0 (3/12) & 47.2 \\
  & Aug  & \textbf{100.0} (3/3) & \textbf{100.0} & \textbf{88.9} (8/9) & \textbf{92.6} & \textbf{91.7} (11/12) & \textbf{94.4} \\
\midrule
\multirow{2}{*}{Pack Fruit (6)}
  & Base & 66.7 (2/3) & 94.4 & 0.0 (0/9) & 31.5 & 16.7 (2/12) & 47.2 \\
  & Aug  & \textbf{100.0} (3/3) & \textbf{100.0} & \textbf{88.9} (8/9) & \textbf{98.1} & \textbf{91.7} (11/12) & \textbf{98.6} \\
\midrule
\multirow{2}{*}{Pack Phone (4)}
  & Base & 33.3 (1/3) & 79.2 & 11.1 (1/9) & 52.8 & 16.7 (2/12) & 59.4 \\
  & Aug  & \textbf{66.7} (2/3) & \textbf{95.8} & \textbf{77.8} (7/9) & \textbf{88.9} & \textbf{75.0} (9/12) & \textbf{90.6} \\
\midrule
\multirow{2}{*}{Charge Earbuds (5)}
  & Base & 33.3 (1/3) & 63.3 & 22.2 (2/9) & 64.4 & 25.0 (3/12) & 64.2 \\
  & Aug  & \textbf{66.7} (2/3) & \textbf{93.3} & \textbf{66.7} (6/9) & \textbf{90.0} & \textbf{66.7} (8/12) & \textbf{90.8} \\
\midrule
\multirow{2}{*}{Shelve Book (3)}
  & Base & \textbf{100.0} (3/3) & \textbf{100.0} & 22.2 (2/9) & 63.0 & 41.7 (5/12) & 72.2 \\
  & Aug  & \textbf{100.0} (3/3) & \textbf{100.0} & \textbf{88.9} (8/9) & \textbf{98.1} & \textbf{91.7} (11/12) & \textbf{98.6} \\
\midrule
\multirow{3}{*}{\textbf{Average}}
  & Base & 66.7 (10/15) & 87.4 & 11.1 (5/45) & 48.3 & 25.0 (15/60) & 58.0 \\
  & Aug  & \textbf{86.7} (13/15) & \textbf{97.8} & \textbf{82.2} (37/45) & \textbf{93.6} & \textbf{83.3} (50/60) & \textbf{94.6} \\
  & $\Delta$ & +20.0 & +10.4 & +71.1 & +45.3 & +58.3 & +36.6 \\
\bottomrule
\end{tabular}
\end{table}

\paragraph{Quantitative results.}
Figure~\ref{fig:robot-generalization} and Table~\ref{tab:robot-generalization} show that offline \ShortOurs{} augmentation raises mean out-of-distribution success from $11.1\%$ to $82.2\%$ and mean progress from $48.3\%$ to $93.6\%$, shrinking the average in-to-out-of-distribution progress drop from $39.1$ to $4.2$ percentage points while also lifting in-distribution success from $66.7\%$ to $86.7\%$. Improvements hold across every regime: on Store Condiments and Pack Fruit, Base fails every out-of-distribution rollout due to early distractor grasps whereas Aug reaches $88.9\%$ success on both; on contact-rich Pack Phone and Charge Earbuds, Aug triples to septuples out-of-distribution success and reaches the final cable-insertion stage on every remaining trial; and on mobile Shelve Book, Aug quadruples out-of-distribution success despite large viewpoint motion.

\begin{figure}[tbp]
\centering
\includegraphics[width=\linewidth]{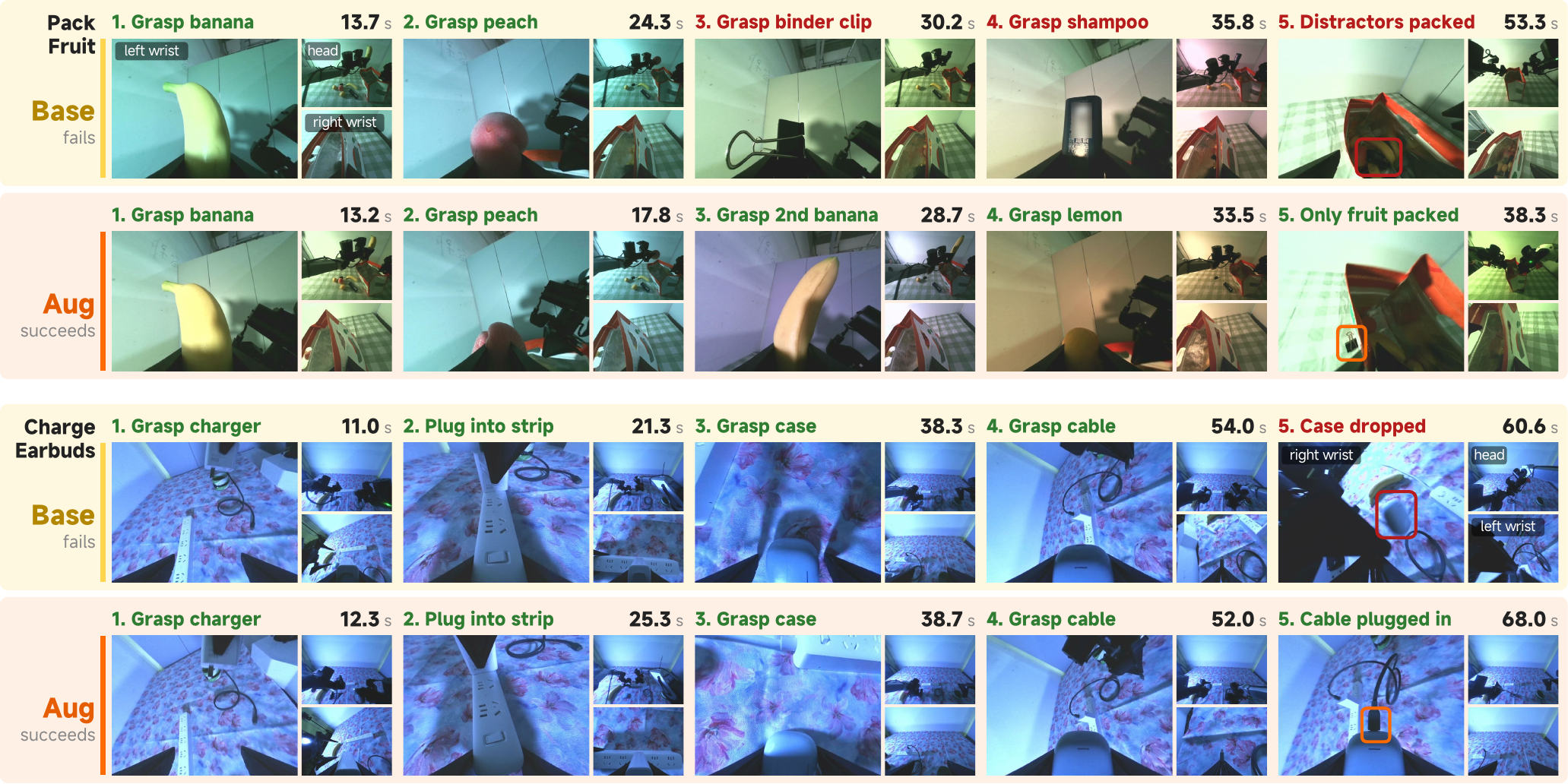}
\caption{Paired OOD rollouts of Base and Aug from matched initial layouts on Pack Fruit and Charge Earbuds. Each step shows the active wrist view alongside the remaining two cameras, with green and red tags marking valid stages and failures: Base grasps distractors on Pack Fruit and drops the earbud case at alignment on Charge Earbuds, whereas Aug completes both tasks.}
\label{fig:robot-rollout}
\end{figure}

\paragraph{Qualitative analysis.}
Paired out-of-distribution rollouts in Figure~\ref{fig:robot-rollout} highlight two mechanisms behind these gains:
\begin{itemize}
    \item \textbf{Distractor rejection on Pack Fruit.} Under dynamic colored lighting and an unseen tablecloth, Base initially packs two fruits before grasping a binder clip and a shampoo bottle, whereas Aug ignores surrounding clutter and packs only target fruit.
    \item \textbf{Contact-rich localization on Charge Earbuds.} Both policies plug in the charger and lift the case, but Base loses alignment and drops the case at insertion whereas Aug seats the cable cleanly into the port under strong color casts.
\end{itemize}

\FloatBarrier

\subsection{\ScanAR{} Efficiency and Quality}
\label{sec:exp-scanar}

\begin{figure}[tbp]
\centering
\includegraphics[height=0.3cm]{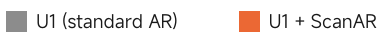}\\[4pt]
\begin{subfigure}[t]{0.49\linewidth}
  \centering
  \includegraphics[width=\linewidth]{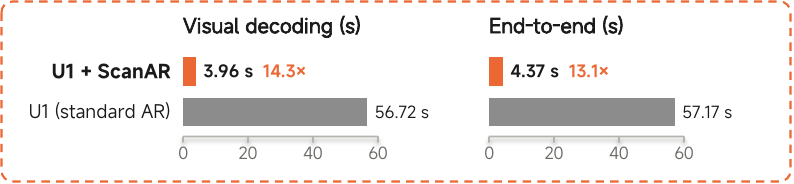}
  \caption{Latency at $512\times512$}
  \label{fig:scanar-tradeoff-latency}
\end{subfigure}\hfill
\begin{subfigure}[t]{0.49\linewidth}
  \centering
  \includegraphics[width=\linewidth]{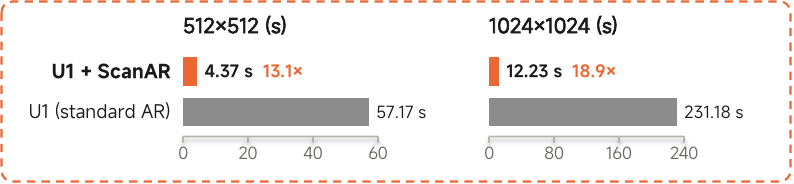}
  \caption{End-to-end latency across resolutions}
  \label{fig:scanar-tradeoff-scaling}
\end{subfigure}\\[6pt]
\begin{subfigure}[t]{\linewidth}
  \centering
  \includegraphics[width=\linewidth]{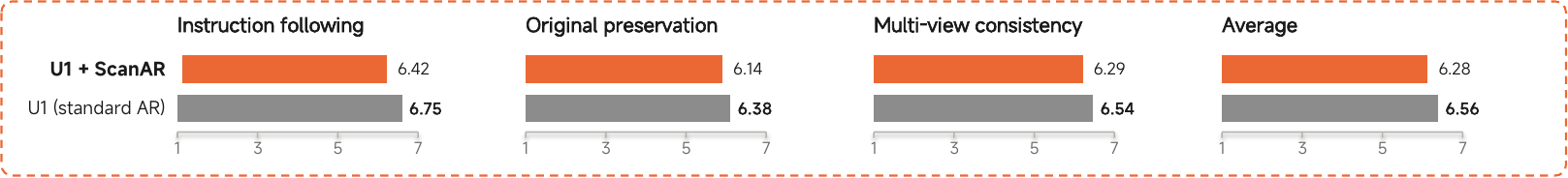}
  \caption{Multi-view editing quality}
  \label{fig:scanar-tradeoff-quality}
\end{subfigure}
\caption{Efficiency and editing quality of standard AR and \ScanAR{} on an NVIDIA H20 GPU. (a)~Visual decoding and end-to-end latency at $512\times512$, with speedup ratios in orange. (b)~Resolution scaling to $1024\times1024$. (c)~Benchmark scores across the 336 multi-view editing cases.}
\label{fig:scanar-tradeoff}
\end{figure}

We evaluate the speed and editing fidelity of \ScanAR{} after 3K full-parameter adaptation steps from \ShortOurs{}, keeping the backbone, vocabulary, and output head unchanged. Table~\ref{tab:scanar-efficiency} and Figure~\ref{fig:scanar-tradeoff} summarize the comparison.

\paragraph{Timing protocol.}
Single-image $512\times512$ synthesis over a $32\times32$ token grid is benchmarked in BF16 on one NVIDIA H20 GPU per model using shared inference code, preallocated KV caches, FlashAttention-2, and batched classifier-free guidance of scale 3.0 at temperature 0.7 and top-$k$ 5,120. Each model runs in its faster execution mode, using static CUDA graphs for standard AR and eager execution for \ScanAR{}, and is timed across 16 runs over eight prompts after warm-up. Decoding latency measures visual-token generation alone, whereas end-to-end latency includes prompt prefill and VQ decoding.

\begin{table}[tbp]
\centering
\small
\caption{Efficiency and editing quality of standard AR and \ScanAR{} on \ShortOurs{}. Latency, throughput, and peak memory are measured for single-image $512\times512$ synthesis on one NVIDIA H20 GPU in BF16 over 16 runs; editing quality is the overall score on the 336-case benchmark.}
\label{tab:scanar-efficiency}
\begin{tabularx}{\linewidth}{@{}YCC@{}}
\toprule
Quantity & Standard AR & \ScanAR \\
\midrule
Visual steps for an $H\!\times\!W$ grid & $HW$ (1{,}024) & $H+W$ (64) \\
Resolution / number of views & $512\times512$ / 1 & $512\times512$ / 1 \\
Batch size / precision & 1 (CFG batched) / BF16 & 1 (CFG batched) / BF16 \\
Training stages& SFT+RL& SFT \\
\midrule
Decoding latency (s) \down & $56.72 \pm 0.68$ & $\mathbf{3.96 \pm 0.04}$ \\
End-to-end latency (s) \down & $57.17 \pm 0.76$ & $\mathbf{4.37 \pm 0.13}$ \\
Throughput (images/s) \up & 0.017 & \textbf{0.229} \\
Peak device memory (GB) \down & 72.8 & \textbf{72.4} \\
Multi-view editing overall score \up & \textbf{6.56} & 6.28 \\
End-to-end speedup & Reference & $\mathbf{13.1\times}$ \\
\bottomrule
\end{tabularx}
\end{table}

\paragraph{Efficiency--quality tradeoff.}
Compressing visual generation from $1{,}024$ token steps to $64$ row steps yields a $14.3\times$ visual-decoding speedup and a $13.1\times$ end-to-end speedup from $57.17\,$s to $4.37\,$s at $512\times512$, with unaltered peak memory since model weights dominate allocation. Speedup increases further with sequence length, reaching $18.9\times$ at $1024\times1024$ where end-to-end latency drops from $231.2\,$s to $12.23\,$s. On the 336-case multi-view editing benchmark, \ScanAR{} remains within $0.3$ points of RL-tuned \ShortOurs{} on every criterion and reaches $6.28$ overall.

\begin{figure}[tbp]
\centering
\includegraphics[width=\linewidth]{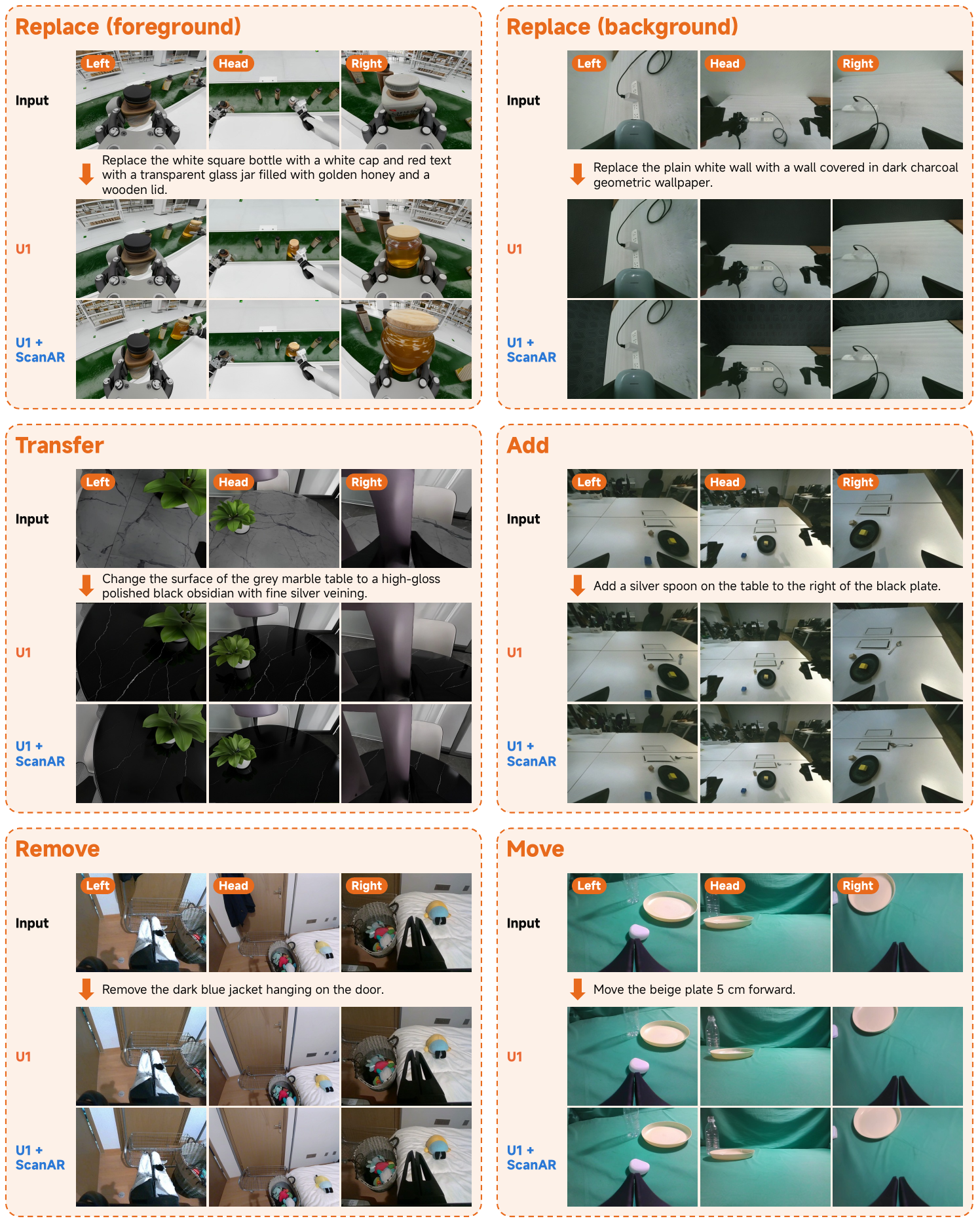}
\caption{Qualitative comparison of standard AR and \ScanAR{} across all six multi-view edit categories. Rows show input views, \ShortOurs{} outputs, and \ScanAR{} outputs across left-wrist, head, and right-wrist cameras.}
\label{fig:scanar-qualitative}
\end{figure}

\paragraph{Qualitative comparison.}
Representative multi-view edits in Figure~\ref{fig:scanar-qualitative} show that \ScanAR{} preserves cross-camera consistency, unedited background structure, and fine high-frequency geometry such as thin cables, foliage, and utensils without introducing row-boundary artifacts.

\FloatBarrier

\clearpage
\section{Related Work}
\label{sec:related_work}

\subsection{Robot Learning and Generative Augmentation}
Large-scale robot learning combines real-world trajectory collection~\cite{brohan2022rt1,walke2023bridgedatav2,oxe2024} with vision-language pre-training to produce generalist visuomotor policies~\cite{brohan2023rt2,kim2024openvla,octo2024,black2024pi0,intelligence2025pi_0_5}. When adapting to specific downstream tasks from a few hours of demonstrations, however, narrow visual coverage still leaves policies vulnerable to unfamiliar lighting, surfaces, and surrounding distractors. Simulation suites~\cite{nasiriany2024robocasa,yin2026geniesim30}, trajectory replay systems~\cite{mandlekar2023mimicgen,jiang2024dexmimicgen}, and video world models that synthesize rollouts or pseudo-actions~\cite{jang2025dreamgen,gigaworld2025,kim2026cosmospolicy} expand training diversity through simulated assets or generated dynamics.

Offline visual augmentation instead diversifies recorded demonstrations while reusing exact ground-truth actions. Early semantic augmentation methods inpaint backgrounds, objects, or robot links in single-camera views~\cite{chen2023genaug,yu2023rosie,chen2024mirage}. Subsequent embodied transfer pipelines introduce geometric conditioning~\cite{zhang2023controlnet,mou2023t2iadapter}, including multimodal spatial maps in Cosmos-Transfer1~\cite{nvidia2025cosmostransfer}, depth and normal maps in GigaWorld-0~\cite{gigaworld2025}, and multi-view depth in Xiaomi-Robotics-U0~\cite{xiaomi_u0_source}. Because geometric maps discard fine surface texture and fix scene layout, they can blur contact-relevant features and cannot directly add, remove, or replace objects. \ShortOurs{} conditions end-to-end on synchronized RGB views and language, supporting both appearance transfer and layout interventions while preserving fine visual cues for downstream policy co-training.

\subsection{Instruction-Guided Editing and Multi-View Synthesis}
Image editing has progressed from diffusion inversion and attention manipulation~\cite{meng2021sdedit,hertz2022prompttoprompt,mokady2023nulltext,kawar2023imagic} to direct instruction-following editors~\cite{brooks2023instructpix2pix,zhang2023magicbrush,sheynin2023emuedit,zhao2024ultraedit} and unified reference-conditioned generators~\cite{ye2023ipadapter,xu2024omnigen,labs2025flux1kontextflowmatching,wu2025qwenimage}. Trained on single-view natural imagery, these models do not enforce 3D agreement across simultaneous robot cameras, often altering object identity, placement, or visibility inconsistently across viewpoints. Conversely, multi-view synthesis models~\cite{liu2023zero123,shi2024mvdream,liu2024syncdreamer,shi2023zero123plusplus,long2024wonder3d,voleti2024sv3d,gao2024cat3d} and radiance-field editors~\cite{haque2023instructnerf2nerf} enforce geometric consistency via explicit camera poses or per-scene 3D reconstruction, which rarely hold for uncalibrated, partially overlapping head and wrist cameras during contact-rich manipulation. Synthesizing embodied observations directly from robot proprioception and scene descriptions poses an analogous cross-frustum challenge without source imagery, as general text-to-image models neither parse numerical arm states nor capture close-range wrist perspectives. \ShortOurs{} addresses both settings in a single autoregressive pass without test-time 3D reconstruction by jointly training direct RGB multi-view editing and state-conditioned multi-view scene generation.

\subsection{Unified Visual Modeling}
Native multimodal transformers~\cite{team2024chameleon,cui2025emu3,xie2024showo,wu2024janus,chen2025januspro} and visual autoregressive generators~\cite{sun2024llamagen,tian2024var,li2024mar} model discrete or continuous image representations alongside language under diverse token factorizations. Building on Emu3.5~\cite{cui2025emu3}, \ShortOurs{} serializes text instructions, structured robot proprioception, source camera views, and target camera views into one autoregressive token stream, combining embodied multi-view editing and state-conditioned scene generation with general text-to-image and any-to-image training.

\subsection{Reward Optimization and Efficient Decoding}
Preference and reinforcement learning align visual generators with human or VLM judgments beyond token likelihood~\cite{xu2023imagereward,kirstain2023pickapic,black2023ddpo,rafailov2023dpo}. Adapting GRPO~\cite{shao2024deepseekmath}, \ShortOurs{} scores complete edited view sets with multi-criteria VLM rewards and feeds high-consistency rollouts back via self-distillation. To reduce the sequential cost of multi-view token generation without architectural changes, \ScanAR{}~\cite{qu2026scanar} complements speculative and parallel AR decoding~\cite{leviathan2023fast,zhou2026flasharefficientposttrainingacceleration} by predicting each image row in parallel after a causal first row.

\FloatBarrier

\section{Conclusion}
\label{sec:conclusion}

We presented \Ours{}, a unified 34B-parameter autoregressive model for direct RGB multi-view editing in embodied scenes, co-trained with state-conditioned multi-view scene generation and general image synthesis. Co-training teaches the model bimanual arm configurations and head--wrist camera perspectives so it can synthesize state-aligned camera triplets without source images, while the editor unifies transfer, replace, add, remove, and move and improves further through VLM-rewarded GRPO and self-distillation. On 336 three-view editing cases, \ShortOurs{} achieves the highest instruction-following and multi-view-consistency scores among the nine evaluated general editors and matches the strongest closed-source baseline overall, although original-content preservation remains a limitation.

Edited observations also improve policy learning in both simulation and physical deployment. Across 12 simulated generalization tasks in RoboDojo, offline \ShortOurs{} augmentation raises mean OOD success of \texttt{XR-1} from 4.4\% to 16.3\% and mean OOD progress from 9.2\% to 21.9\% while maintaining ID performance. Across five real-robot tasks trained from 1--8 hours of demonstrations each, offline \ShortOurs{} augmentation raises mean OOD success from 11.1\% to 82.2\%, or from 5 to 37 successful trials out of 45, and lifts mean OOD progress from 48.3\% to 93.6\% alongside an ID success gain from 66.7\% to 86.7\%. Edited observations thus expand the visual coverage of existing action supervision without requiring an inference-time world model. Separately, \ScanAR{} cuts single-image $512\times512$ end-to-end latency on an H20 from 57.17 to 4.37 seconds for a $13.1\times$ speedup, trading 0.28 points in overall multi-view editing score against standard AR. Together, these results show that controllable multi-view editing is a practical data tool for embodied learning. Natural next steps include extending cross-view consistency over time, using state-conditioned scene generation to initialize synthetic trajectories, improving content preservation and physical fidelity, and evaluating broader robot and camera setups.

\clearpage

\FloatBarrier
\clearpage
\section*{Contributions}
\setlength{\parskip}{5pt} 
\setlength{\itemsep}{0pt} 
\label{contributions}
$^*$Core contributors, alphabetically listed by last name ~~~$^{**}$External contributor \\

\begin{multicols}{-2}

\textbf{Project Lead}:
\begin{itemize}
    \item Xinghang Li
\end{itemize}

\textbf{Data}: 
\begin{itemize}
    \item Jiahang Cao$^*$
    \item Jun Guo$^*$
    \item Hang Lai$^*$
    \item Qiwei Li$^*$
    \item Kangchen Lv$^*$
    \item Long Qian$^*$
    \item Jingen Qu$^*$
    \item Jiaxi Song$^*$
    \item Yingbo Tang$^*$
    \item Yueze Wang$^*$
    \item Hongyu Yan$^*$
    \item Zhengshen Zhang
    \item Xi Chen
    \item Nan Sun
    \item Mengzhen Liu
    \item Heyun Wang
    \item Yunhong Wang
    \item Caoyu Xia
\end{itemize}

\textbf{Training}: 
\begin{itemize}
    \item Jiahang Cao$^*$
    \item Jun Guo$^*$
    \item Qiwei Li$^*$
    \item Long Qian$^*$
    \item Jingen Qu$^*$
    \item Jiaxi Song$^*$
    \item Hongyu Yan$^*$
    \item Yingbo Tang
    \item Zhengshen Zhang
    \item Xi Chen
\end{itemize}

\textbf{Deployment \& Experiments}: 
\begin{itemize}
    \item Jiahang Cao$^*$
    \item Jun Guo$^*$
    \item Xiaoshen Han$^*$
    \item Hang Lai$^*$
    \item Jiaxi Song$^*$
    \item Zhengshen Zhang$^*$
    \item Jiayi Chen
    \item Kangchen Lv
    \item Futeng Liu
    \item Wanli Peng
\end{itemize}

\textbf{Infra \& Inference Speedup}: 
\begin{itemize}
    \item Xi Chen$^*$
    \item Jingen Qu$^*$
    \item Yingbo Tang$^*$
\end{itemize}

\textbf{Senior Lead}: 
\begin{itemize}
    \item Tao Kong$^*$
    \item Diyun Xiang
    \item Hangjun Ye
    \item Heng Qu
    \item Huaping Liu$^{**}$
\end{itemize}

\end{multicols}
\vspace{-10px}

\section*{Acknowledgment}
\label{Acknowledgment}

We would like to express our sincere appreciation to the broader team for their tremendous support, including those not listed above: Heng Yao, Li Jiang, Xiaoke Xilinjueluo, Dongsheng Li, Qingyi Li, Qi Liu, Yayun Liu, Jun Xia, Feng Qiu, Donghao Wang, Chaofan Yin, Dong Wang, Liangliang He, Jiaxin Liu, Kang Zhou, Shuoxue Bi, Yingchao Zhou, Kun Ma, Yiwei Zhou.
\appendix
\section{Implementation and Reproducibility Details}
\label{app:implementation}

This section summarizes the model architecture and optimization settings for \ShortOurs{} and its \ScanAR{} variant across the three training stages in Table~\ref{tab:app-stages}: multi-task supervised fine-tuning, GRPO reinforcement learning for multi-view editing, and row-parallel \ScanAR{} adaptation.

\begin{table}[h]
\centering
\small
\caption{Training stages of \ShortOurs{} and \ShortOurs{} + \ScanAR{}.}
\label{tab:app-stages}
\begin{tabularx}{\linewidth}{@{}llXlr@{}}
\toprule
Model & Stage & Initialization & Data & Steps \\
\midrule
U1 & SFT & Emu3.5 & SFT mixture (Table~\ref{tab:app-mixture}) & 10{,}000 \\
U1 & RL (GRPO) & U1 SFT checkpoint (step 10{,}000) & RL prompts (Table~\ref{tab:training-data}) & 130 \\
U1 + \ScanAR{} & SFT & U1 RL checkpoint (step 130) & same SFT mixture & 3{,}000 \\
\bottomrule
\end{tabularx}
\end{table}

\subsection{Model}
Initialized from Emu3.5~\cite{cui2025emu3}, \ShortOurs{} uses a 64-layer decoder-only Transformer with hidden dimension 5{,}120, SwiGLU feed-forward dimension 25{,}600, and 64 query heads of dimension 128 grouped over 8 key-value heads. Normalization uses RMSNorm with QK-norm, rotary embeddings with base $10^6$, no linear biases, and untied embeddings over a 64-aligned vocabulary of 282{,}926 tokens comprising 151{,}851 text tokens, 131{,}072 visual tokens, and three image delimiters. Text and visual tokens share one prediction head with equal loss weights.

\subsection{Supervised Fine-Tuning}
SFT minimizes next-token cross-entropy on target tokens only, packing samples into 8{,}192-token sequences without cross-sample position or mask resets. Training uses 8-way tensor and sequence parallelism, a distributed optimizer, full activation checkpointing, and BF16 compute with FP32 softmax and gradient accumulation under the hyperparameters in Table~\ref{tab:app-sft}.

\begin{table}[h]
\centering
\small
\caption{Supervised fine-tuning hyperparameters of \ShortOurs{}.}
\label{tab:app-sft}
\begin{tabularx}{\linewidth}{@{}lX@{}}
\toprule
Setting & Value \\
\midrule
Training steps & 10{,}000 \\
Global batch size & 1{,}024 sequences (micro batch 1) \\
Sequence length & 8{,}192 tokens, packed \\
Optimizer & Adam, $\beta_1=0.9$, $\beta_2=0.95$, $\epsilon=10^{-8}$ \\
Peak / minimum learning rate & $1\times10^{-5}$ / $1\times10^{-6}$ \\
Learning-rate schedule & linear warm-up over 1\% of training, cosine decay over 12{,}000 steps \\
Weight decay & 0.1 \\
Gradient clipping & 5.0 \\
Dropout (attention / hidden) & 0.1 / 0.1 \\
Precision & BF16 \\
\bottomrule
\end{tabularx}
\end{table}

The SFT corpus combines 170 packed data sources whose sampling weights are grouped in Table~\ref{tab:app-mixture}, with per-source sample counts in Table~\ref{tab:training-data} and data construction pipelines in Sections~\ref{sec:mv-editing}--\ref{sec:cotrain}.

\begin{table}[h]
\centering
\small
\caption{Sampling weights across task groups in the SFT mixture.}
\label{tab:app-mixture}
\begin{tabular}{lrr}
\toprule
Task group & Sources & Share \\
\midrule
Multi-view editing (self-distilled) & 45 & 2.5\% \\
Multi-view editing (simulation) & 7 & 5.2\% \\
Single-view editing & 20 & 4.8\% \\
Depth-conditioned multi-view generation & 12 & 5.6\% \\
Camera-view editing & 14 & 5.0\% \\
State-conditioned scene generation & 8 & 4.2\% \\
General T2I & 15 & 16.3\% \\
General X2I & 49 & 56.4\% \\
\midrule
Total & 170 & 100\% \\
\bottomrule
\end{tabular}
\end{table}

\subsection{Reinforcement Learning}
GRPO post-training in Section~\ref{sec:rl} initializes from the 10K-step SFT checkpoint and trains on 16.0K three-view prompts from Table~\ref{tab:training-data}, sampling 128 prompts and eight rollouts per prompt at each step under classifier-free guidance of scale 3.0. Gemini~4 Argon scores the five reward criteria of Section~\ref{sec:rl} with weights 0.3 for instruction following, 0.2 each for original preservation, multi-view consistency, and physical plausibility, and 0.1 for image quality. Table~\ref{tab:app-rl} lists full GRPO settings.

\begin{table}[h]
\centering
\small
\caption{GRPO hyperparameters of \ShortOurs{}.}
\label{tab:app-rl}
\begin{tabularx}{\linewidth}{@{}lX@{}}
\toprule
Setting & Value \\
\midrule
Training steps & 130\\
Prompts per step / rollouts per prompt & 128 / 8 \\
Updates per step & 4 mini-batches of 32 prompts, one epoch \\
Optimizer & AdamW, constant learning rate $1\times10^{-6}$, no warm-up \\
Weight decay / gradient clipping & 0.01 / 1.0 \\
Policy objective & clipped ratio, $\epsilon_{\mathrm{clip}}=0.2$, token-mean loss \\
KL regularization & low-variance KL loss to the SFT model (coefficient 0.05); no KL term in the reward \\
Rollout sampling & CFG 3.0 (constant), temperature 1.0, top-$k$ 65{,}536, top-$p$ 1.0 \\
Reward judge & Gemini 4 Argon \\
Hardware & 16 nodes $\times$ 8 GPUs, FSDP, BF16 \\
\bottomrule
\end{tabularx}
\end{table}

\subsection{\ScanAR{} Adaptation}
\ScanAR{} initializes from the step-130 RL checkpoint without architectural or vocabulary changes and trains for 3{,}000 steps under the SFT mixture and optimizer settings of Tables~\ref{tab:app-sft} and~\ref{tab:app-mixture}, replacing causal visual-token prediction with the row-parallel objective of Section~\ref{sec:scanar}; inference benchmarks appear in Section~\ref{sec:exp-scanar}.

\section{Evaluation Rubrics and Illustrative Prompts}
\label{app:evaluation}

\paragraph{Scene-generation rubric.}
In the standalone qualitative study of Section~\ref{sec:exp-scene-generation}, scene generation is assessed across robot-state alignment, description adherence, cross-view geometric agreement, and image fidelity, evaluating full camera triplets while accounting for legitimate arm and object occlusions.

\paragraph{Editing rubric.}
On the benchmark of Section~\ref{sec:exp-editing}, Gemini~4 Argon~\cite{google2026gemini4argon} grades each output triplet at temperature~0 with high reasoning budget given the camera layout, operation type, instruction, source views, and edited views. Instruction following, original preservation, and multi-view consistency are scored independently as integers from 1 to 10 by first selecting one of five anchored score bands and then refining within the band by defect severity, attributing each flaw strictly to its corresponding criterion. Operation-specific checklists govern instruction following and preservation across add, remove, replace, transfer, move, and lighting, whereas multi-view consistency applies a unified 3D coherence check relative to the source viewpoints: viewpoint-dependent perspective, highlights, and gripper occlusions are permitted, while cross-camera contradictions or lost wrist viewpoints are penalized. Each evaluation outputs structured JSON containing evidence statements before band assignments; Table~\ref{tab:prompt-examples} provides representative prompt templates.
\begin{table}[t]
\centering
\small
\caption{Representative natural-language prompt templates across multi-view editing, state-conditioned scene generation, and general synthesis tasks; spatial directions are specified in the egocentric head-camera frame.}
\label{tab:prompt-examples}
\begin{tabularx}{\linewidth}{@{}lY@{}}
\toprule
Task / edit & Illustrative natural-language content \\
\midrule
Transfer & Change the color and material of the red cup to frosted blue glass, keeping its shape, size, and position. \\
Transfer (lighting) & Change the lighting to warm indoor light while preserving scene geometry. \\
Replace & Replace the red cup with a white ceramic bowl at the same workspace location. \\
Add & Add a metal spoon on the wooden table beside the red cup. \\
Remove & Remove the red cup while preserving unrelated content. \\
Move & Move the red cup 10 cm backward while preserving its identity. \\
Scene generation & Generate the synchronized camera views for the supplied robot state. A red cup rests on a wooden workspace under diffuse daylight. \\
General T2I & A ceramic bowl on a wooden table, illuminated by soft window light. \\
General X2I & Using the reference image, change the bowl's material to glass while preserving the composition. \\
\bottomrule
\end{tabularx}
\end{table}

\section{Simulation Protocol and Per-Task Results}
\label{app:sim}
Table~\ref{tab:sim-generalization} reports per-task Clean and Random results for the RoboDojo evaluation in Section~\ref{sec:exp-sim}. Each of the 12 tasks provides 100 official demonstrations on the dual-arm ARX-X5 embodiment, converted into 30-step end-effector delta action chunks under shared normalization statistics computed across all $1{,}200$ episodes. Both Base and Aug initialize from the released 5B \texttt{XR-1} weights and train jointly for 60{,}000 gradient steps on 32 GPUs at global batch size 256, using cosine learning-rate decay from $1\times10^{-5}$ to $5\times10^{-7}$ after 500 warm-up steps. Offline \ShortOurs{} edits are sampled uniformly across the five edit categories for the 10 tasks whose Random split introduces clutter, while omitting distractor addition on Pack Objects into Box and Sweep Blocks because exhaustive tabletop clearing defines completion and added items would create ambiguous targets. Following the official benchmark protocol, each policy is evaluated across three random seeds of 25 episodes per task and split, totaling 75 rollouts per cell, with stage-wise progress measured by RoboDojo's native milestone rewards.

\begin{table}[tbp]
\centering
\small
\caption{Per-task simulation results of Base and Aug across the 12 RoboDojo generalization tasks over 75 rollouts per split and $1{,}800$ rollouts per policy, reporting full-task success rate (SR), milestone progress (Prog), and gains $\Delta$ of Aug over Base. Task averages weight all 12 tasks equally; best non-zero values per task and column are in bold.}
\label{tab:sim-generalization}
\setlength{\tabcolsep}{7pt}
\begin{tabular}{@{}l l c c c c@{}}
\toprule
\multirow{2}{*}{Task} & \multirow{2}{*}{Policy} & \multicolumn{2}{c}{Clean} & \multicolumn{2}{c}{Random} \\
\cmidrule(lr){3-4}\cmidrule(lr){5-6}
& & SR (\%) \up & Prog (\%) \up & SR (\%) \up & Prog (\%) \up \\
\midrule
\multirow{2}{*}{Stack Bowls}
  & Base & \textbf{84.0} (63/75) & \textbf{86.2} & 13.3 (10/75) & 22.3 \\
  & Aug  & 78.7 (59/75) & 81.1 & \textbf{68.0} (51/75) & \textbf{71.2} \\
\midrule
\multirow{2}{*}{Stack Blocks}
  & Base & 14.7 (11/75) & 23.3 & 0.0 (0/75) & 0.2 \\
  & Aug  & \textbf{24.0} (18/75) & \textbf{30.2} & \textbf{2.7} (2/75) & \textbf{8.5} \\
\midrule
\multirow{2}{*}{Sort Nesting Dolls}
  & Base & 18.7 (14/75) & 18.7 & 0.0 (0/75) & 0.0 \\
  & Aug  & \textbf{20.0} (15/75) & \textbf{20.0} & \textbf{6.7} (5/75) & \textbf{6.7} \\
\midrule
\multirow{2}{*}{Arrange Largest Number}
  & Base & \textbf{10.7} (8/75) & \textbf{18.2} & 0.0 (0/75) & 0.7 \\
  & Aug  & 6.7 (5/75) & 13.9 & \textbf{1.3} (1/75) & \textbf{5.1} \\
\midrule
\multirow{2}{*}{Pack Objects into Box}
  & Base & 8.0 (6/75) & 33.1 & 1.3 (1/75) & 18.9 \\
  & Aug  & \textbf{10.7} (8/75) & \textbf{33.3} & \textbf{9.3} (7/75) & \textbf{29.7} \\
\midrule
\multirow{2}{*}{Hang Mugs}
  & Base & \textbf{13.3} (10/75) & \textbf{31.1} & 0.0 (0/75) & 5.5 \\
  & Aug  & 12.0 (9/75) & 29.0 & 0.0 (0/75) & \textbf{9.7} \\
\midrule
\multirow{2}{*}{Pour Liquid into Cup}
  & Base & \textbf{58.7} (44/75) & \textbf{58.7} & 26.7 (20/75) & 26.7 \\
  & Aug  & 57.3 (43/75) & 57.3 & \textbf{49.3} (37/75) & \textbf{49.3} \\
\midrule
\multirow{2}{*}{Fold Clothes}
  & Base & \textbf{56.0} (42/75) & \textbf{60.0} & 0.0 (0/75) & 3.2 \\
  & Aug  & \textbf{56.0} (42/75) & 58.9 & \textbf{28.0} (21/75) & \textbf{30.1} \\
\midrule
\multirow{2}{*}{Store Laptop \& Headphones}
  & Base & 9.3 (7/75) & 28.8 & 9.3 (7/75) & 25.1 \\
  & Aug  & \textbf{17.3} (13/75) & \textbf{33.1} & \textbf{25.3} (19/75) & \textbf{40.3} \\
\midrule
\multirow{2}{*}{Make Toast}
  & Base & \textbf{6.7} (5/75) & \textbf{14.0} & 2.7 (2/75) & 8.0 \\
  & Aug  & 4.0 (3/75) & 11.3 & \textbf{4.0} (3/75) & \textbf{10.7} \\
\midrule
\multirow{2}{*}{Push T}
  & Base & \textbf{2.7} (2/75) & \textbf{2.7} & 0.0 (0/75) & 0.0 \\
  & Aug  & \textbf{2.7} (2/75) & \textbf{2.7} & \textbf{1.3} (1/75) & \textbf{1.3} \\
\midrule
\multirow{2}{*}{Sweep Blocks}
  & Base & \textbf{12.0} (9/75) & \textbf{12.0} & 0.0 (0/75) & 0.0 \\
  & Aug  & 4.0 (3/75) & 4.0 & 0.0 (0/75) & 0.0 \\
\midrule
\multirow{3}{*}{\textbf{Average}}
  & Base & \textbf{24.6} (221/900) & \textbf{32.2} & 4.4 (40/900) & 9.2 \\
  & Aug  & 24.4 (220/900) & 31.2 & \textbf{16.3} (147/900) & \textbf{21.9} \\
  & $\Delta$ & $-0.1$ & $-1.0$ & $+11.9$ & $+12.7$ \\
\bottomrule
\end{tabular}
\end{table}

\FloatBarrier
\section{Real-Robot Tasks and Evaluation Protocol}
\label{app:robot}
Table~\ref{tab:robot-tasks} defines the stage-wise scoring rubrics for the five bimanual real-robot tasks of Section~\ref{sec:exp-robot}, ordered consistently with Table~\ref{tab:robot-generalization} and Figures~\ref{fig:real_settings_layouts} and~\ref{fig:robot-generalization}. Stages award $1.0$ for full completion and $0.5$ where partial credit applies; raw scores are normalized by milestone count $K$ to compute task progress, full success requires achieving $K$, and grasping any distractor terminates further scoring for that trial.

For each task, Base and Aug post-train for 10K steps at global batch size 384, with Aug substituting offline \ShortOurs-edited triplets at probability $p_{\mathrm{aug}}=0.5$. Demonstration budgets are 8~hours for Pack Phone, 5~hours for Charge Earbuds, and 1~hour each for Store Condiments, Pack Fruit, and Shelve Book. Evaluation rollouts run up to 120~seconds from matched, manually reset initial layouts across the ID and \textsc{OOD-1}--\textsc{OOD-3} scenes in Figure~\ref{fig:real_settings_layouts}.
\begin{table}[htbp]
\centering
\small
\caption{Stage-wise scoring rubric for the five real-robot tasks. Stages award $1.0$ for full completion and $0.5$ where partial credit applies; task progress divides the raw score by $K$, full success requires $K$, and distractor grasps terminate further credit.}
\label{tab:robot-tasks}
\setlength{\tabcolsep}{4pt}
\begin{tabularx}{\linewidth}{@{}l c X X@{}}
\toprule
Task ($K$) & Stage & Full credit (score $1.0$) & Half credit (score $0.5$) \\
\midrule
Store Condiments (3)
  & 1--3 & Each condiment bottle stored in the organizer ($1.0$ each) & -- \\
\midrule
Pack Fruit (6)
  & 1--6 & Each fruit item placed into the bag ($1.0$ each) & -- \\
\midrule
\multirow{4}{*}{Pack Phone (4)}
  & 1 & Phone grasped & -- \\
  & 2 & Phone placed into the box & -- \\
  & 3 & Lid grasped & -- \\
  & 4 & Lid fully closed on the box & Lid placed on the box but not fully closed \\
\midrule
\multirow{5}{*}{Charge Earbuds (5)}
  & 1 & Charger grasped & -- \\
  & 2 & Charger fully plugged into the power strip & Charger inserted but not fully seated \\
  & 3 & Earbud case grasped & -- \\
  & 4 & Case oriented to expose the charging port and cable grasped & -- \\
  & 5 & Cable fully inserted into the charging port & Cable inserted but not fully seated \\
\midrule
\multirow{3}{*}{Shelve Book (3)}
  & 1 & Right arm stabilizes the book & -- \\
  & 2 & Left arm grasps and lifts the book & -- \\
  & 3 & Book placed upright on the shelf & Book placed on the shelf, protruding past the edge \\
\bottomrule
\end{tabularx}
\end{table}

\FloatBarrier
\section{Additional Multi-View Editing Results}
\label{app:editing-examples}
\begin{figure}[p]
\centering
\includegraphics[width=\linewidth]{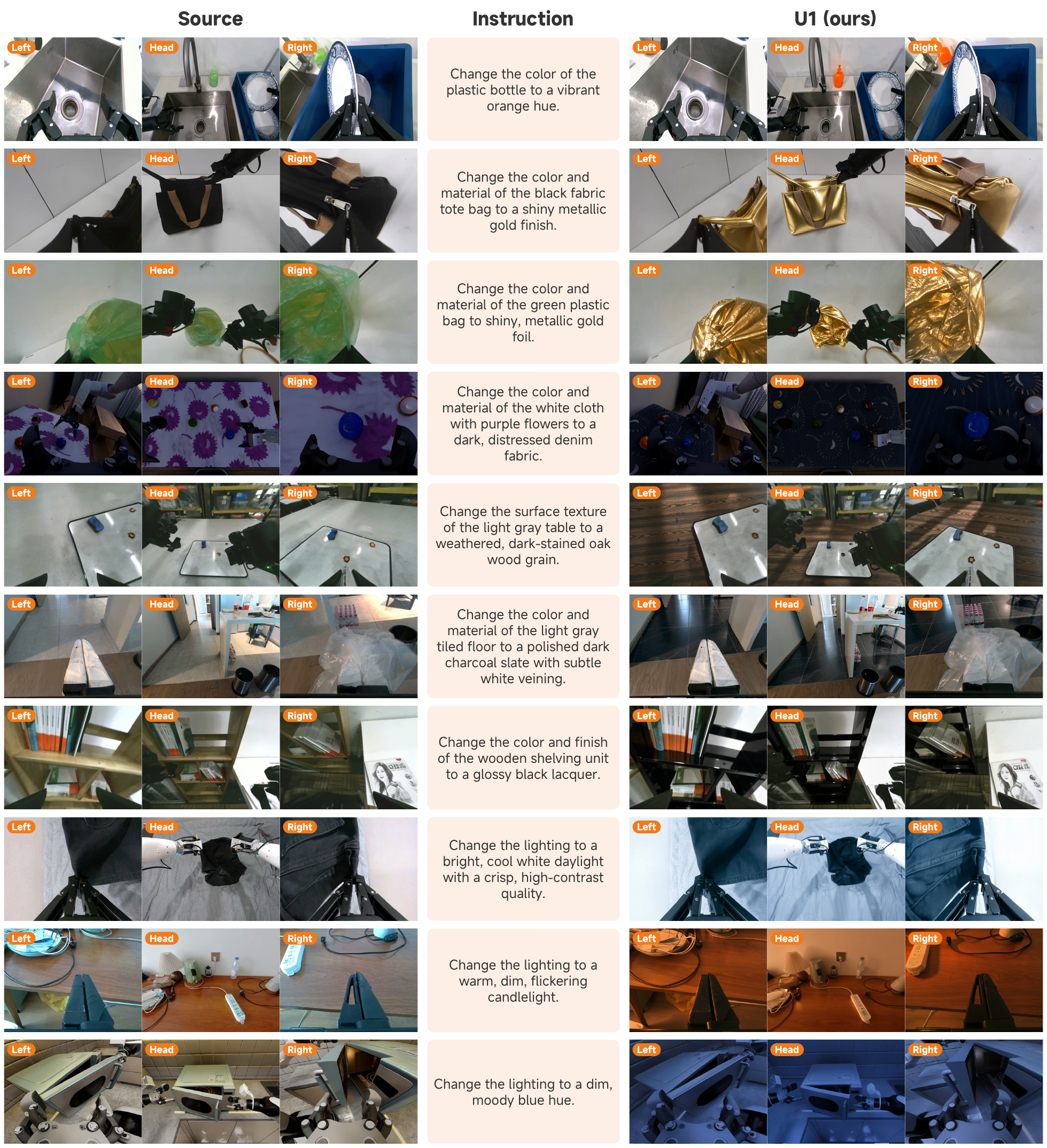}
\caption{Additional transfer outputs of \ShortOurs{} across foreground objects, workspaces, backgrounds, and lighting, showing source views, instructions, and edited left-wrist, head, and right-wrist views.}
\label{fig:appendix-edit-transfer}
\end{figure}

\begin{figure}[p]
\centering
\includegraphics[width=\linewidth]{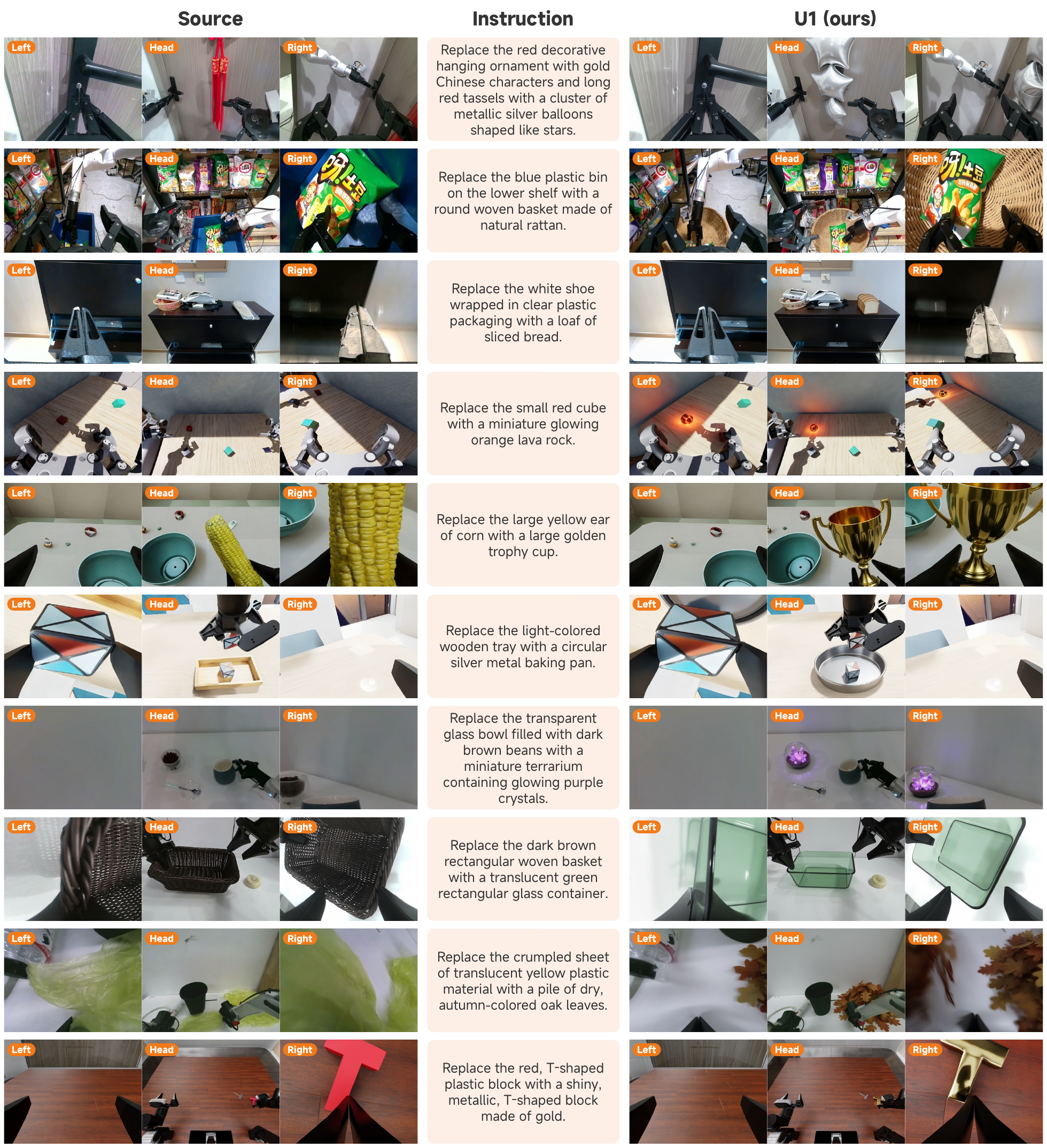}
\caption{Additional foreground replacement outputs of \ShortOurs{}, following the layout of Figure~\ref{fig:appendix-edit-transfer}.}
\label{fig:appendix-edit-replace-fg}
\end{figure}

\begin{figure}[p]
\centering
\includegraphics[width=\linewidth]{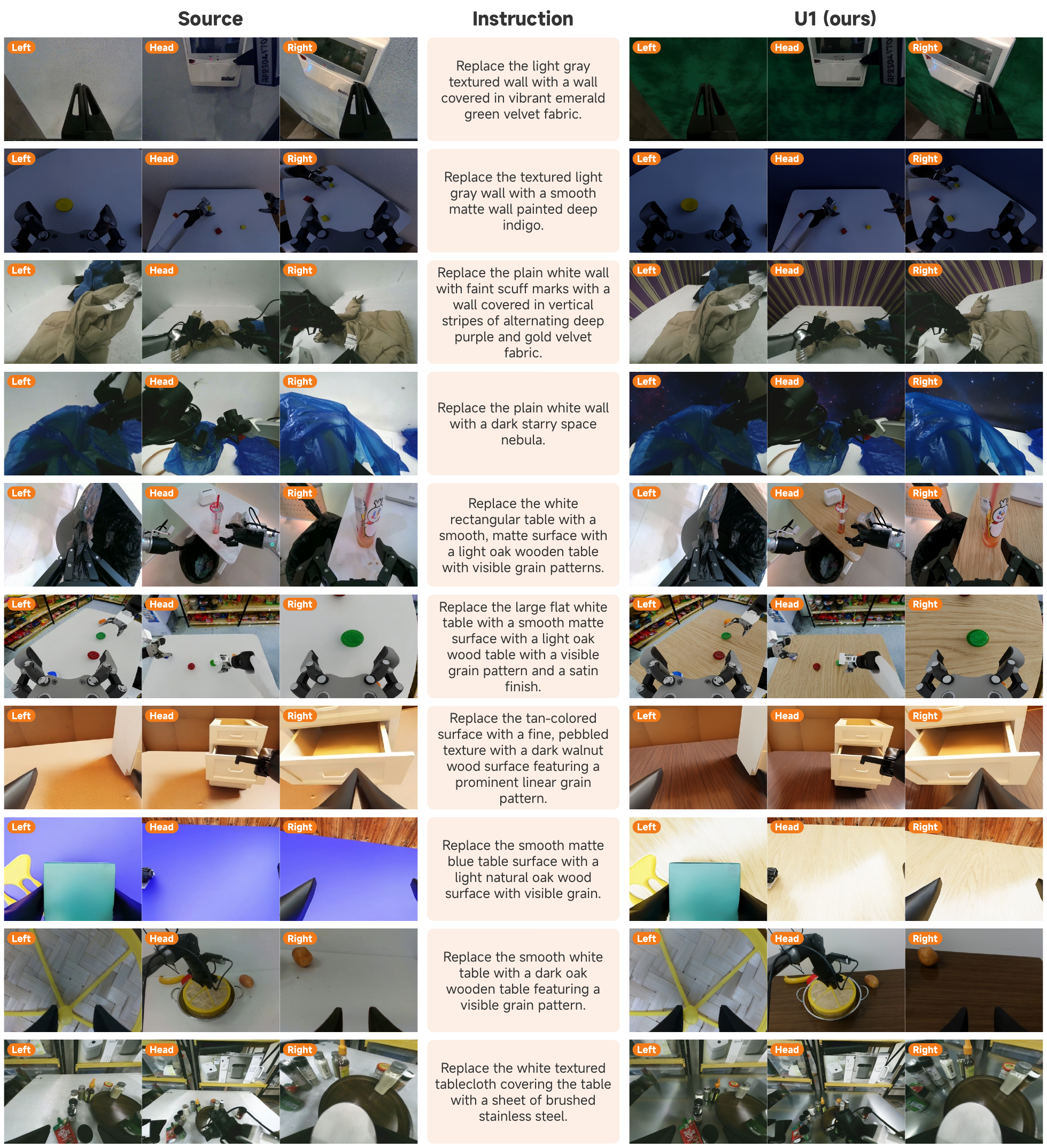}
\caption{Additional background and workspace replacement outputs of \ShortOurs{}, following the layout of Figure~\ref{fig:appendix-edit-transfer}.}
\label{fig:appendix-edit-replace-bg}
\end{figure}

\begin{figure}[p]
\centering
\includegraphics[width=\linewidth]{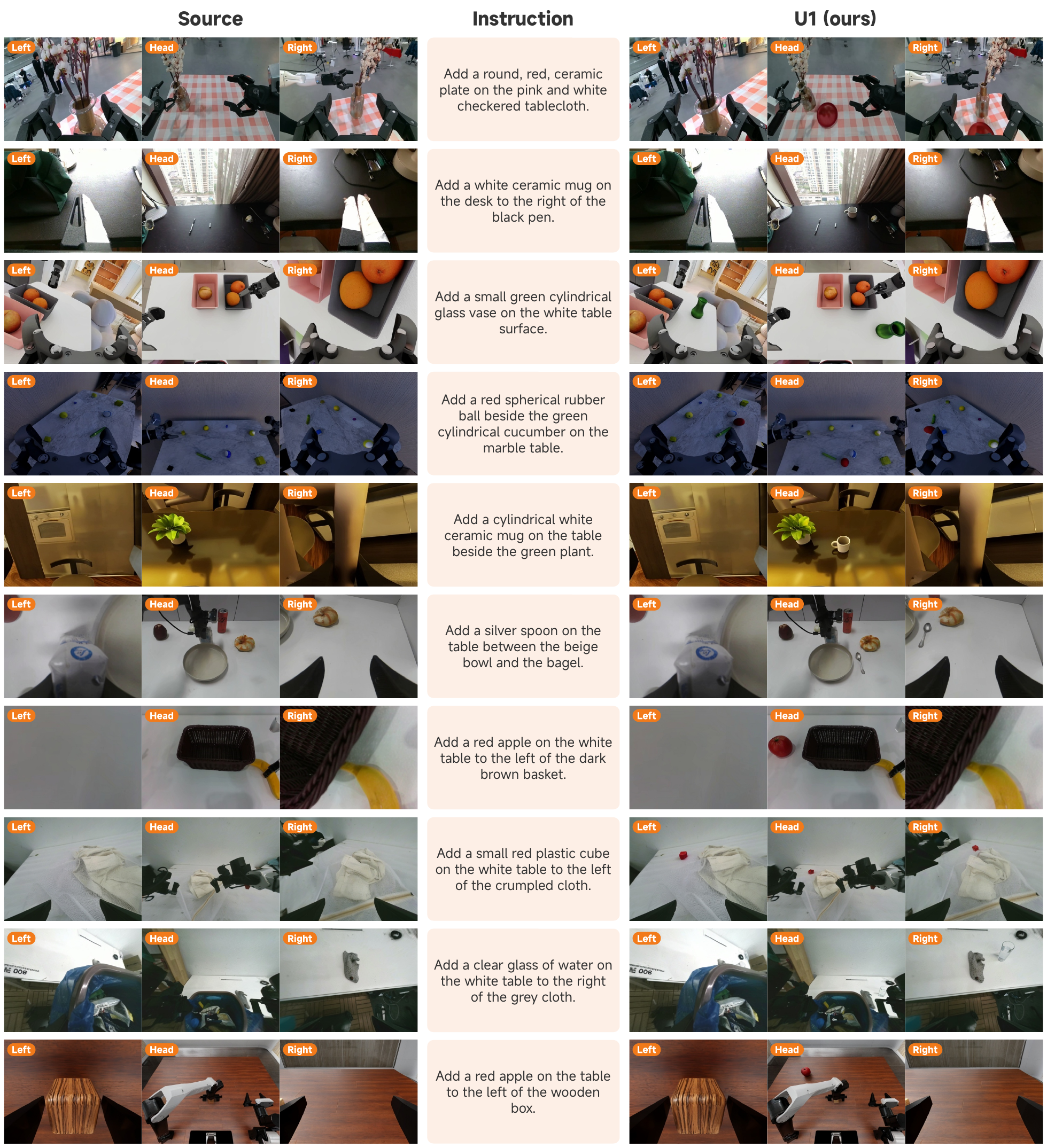}
\caption{Additional object addition outputs of \ShortOurs{}, following the layout of Figure~\ref{fig:appendix-edit-transfer}.}
\label{fig:appendix-edit-add}
\end{figure}

\begin{figure}[p]
\centering
\includegraphics[width=\linewidth]{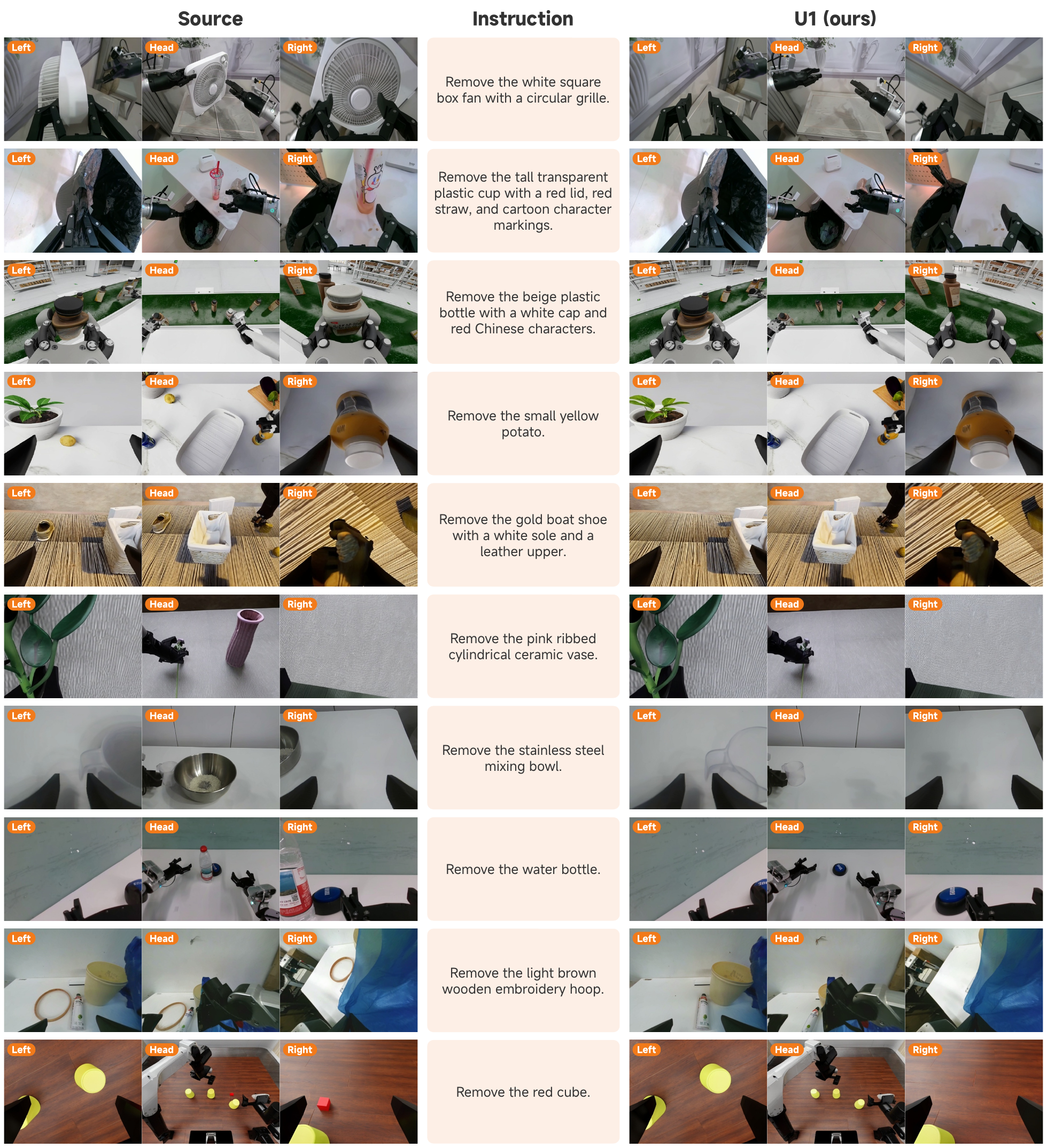}
\caption{Additional object removal outputs of \ShortOurs{}, following the layout of Figure~\ref{fig:appendix-edit-transfer}.}
\label{fig:appendix-edit-remove}
\end{figure}

\begin{figure}[p]
\centering
\includegraphics[width=\linewidth]{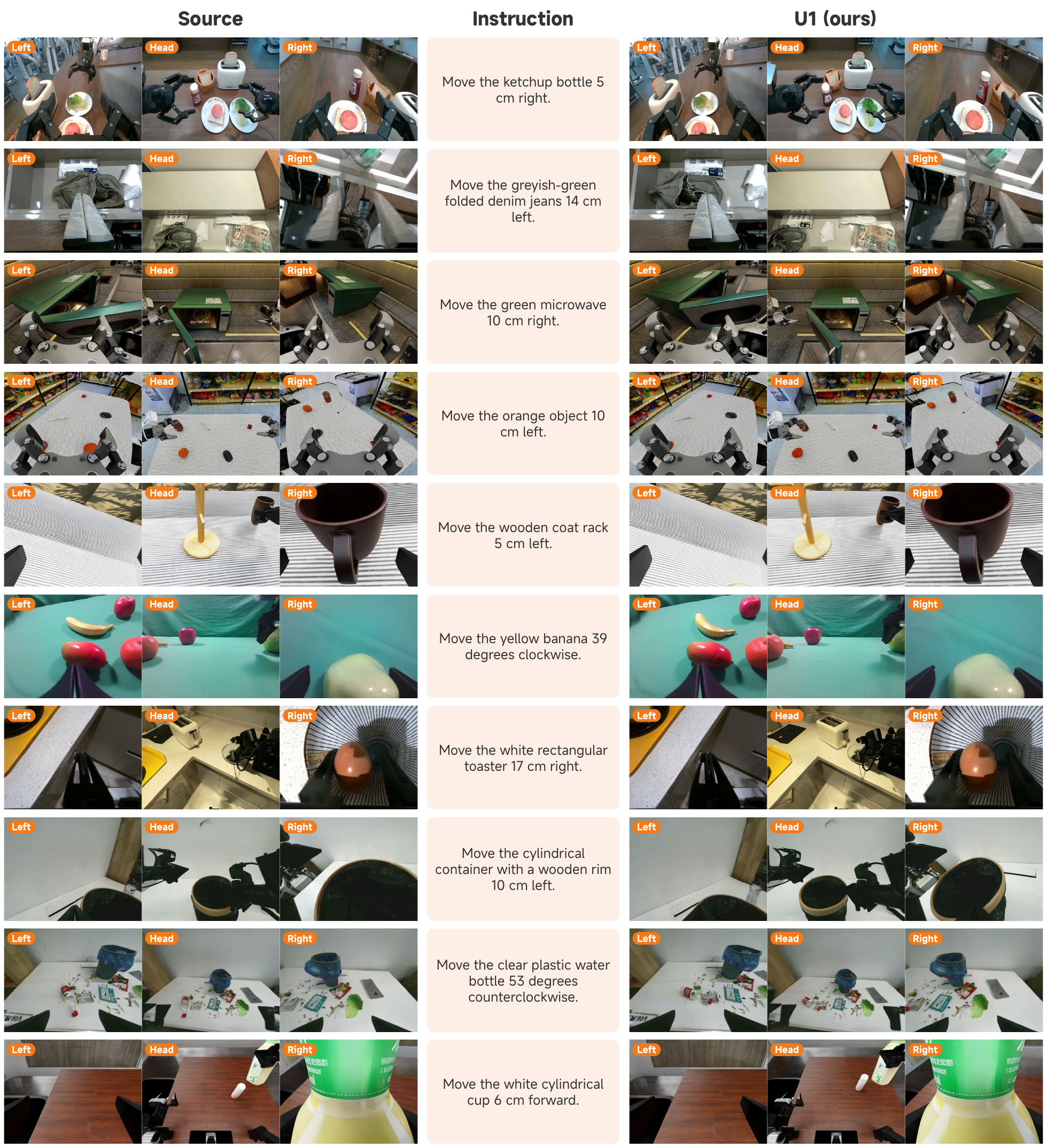}
\caption{Additional egocentric spatial movement outputs of \ShortOurs{}, following the layout of Figure~\ref{fig:appendix-edit-transfer}.}
\label{fig:appendix-edit-move}
\end{figure}

Figures~\ref{fig:appendix-edit-transfer}--\ref{fig:appendix-edit-move} provide additional disjoint benchmark outputs of \ShortOurs{} across transfer, foreground replacement, background and workspace replacement, addition, removal, and spatial movement.

\clearpage
\bibliographystyle{plainnat}
\bibliography{references}
\end{document}